\documentclass{article}
\usepackage{iclr2027_conference,times}
\usepackage{amsmath,amsfonts,bm}
\usepackage{pifont}

\def\eqref#1{equation~\ref{#1}}
\def\1{\bm{1}}

\DeclareMathAlphabet{\mathsfit}{\encodingdefault}{\sfdefault}{m}{sl}
\SetMathAlphabet{\mathsfit}{bold}{\encodingdefault}{\sfdefault}{bx}{n}

\DeclareMathOperator*{\argmax}{arg\,max}

\usepackage[T1]{fontenc}
\usepackage{microtype}
\usepackage[utf8]{inputenc}
\usepackage{hyperref}
\usepackage{url}
\usepackage{xcolor}
\usepackage{amsmath,amssymb,mathtools,amsthm}
\usepackage{xspace,multirow,enumitem,booktabs}
\usepackage{natbib}
\usepackage{makecell}

\usepackage{graphicx,float, wrapfig}

\hypersetup{hidelinks}

\newcommand{\acronym}{\textcolor[HTML]{958DCB}{\text{SOUR}}\xspace}
\newcommand{\sourmist}{MIST$^{\acronym}$\xspace}

\author{%
Hongxuan Liu\thanks{Equal contribution.\quad $^{\dagger}$Corresponding author.}\ \ \ \ 
Mrunali Manjrekar\footnotemark[1]\ \ \ \ 
Runzhong Wang$^\dagger$\ \ \ \ 
Connor W. Coley$^\dagger$ \\
Massachusetts Institute of Technology, Cambridge, MA, USA \\
\texttt{\{hongxuan,mrunali,runzhong,ccoley\}@mit.edu}
}
\title{\acronym: Scaling Synthetic Data for Small Molecule Structure Elucidation via Train- and Test-Time Guidance}

\iclrfinalcopy

\begin{document}
\setlength{\parskip}{5pt}
\maketitle
\vspace{-8pt}

\begin{abstract}
Synthetic data can reduce reliance on scarce experimental annotations %for small-molecule structure elucidation, 
but naively increasing its volume does not guarantee that it improves model performance. %better inverse prediction. 
This is pronounced for structural elucidation from tandem mass spectra, where high-quality experimental annotation is limited and spectral simulators remain imperfect.
We introduce \acronym, a framework for scaling synthetic supervision at training and/or test time by tailoring it to experimental evidence and accommodating imperfect simulations. We use forward simulation to select synthetic examples relevant to experimental spectra of interest and construct virtual refinement trajectories. In training, this supervision supports spectral encoder adaptation and teaches an autoregressive generator to interpret imperfect fingerprints and revise candidate structures. At test time, observed spectra guide query-specific adaptation, while comparisons with newly simulated spectra provide feedback for iterative correction. Our empirical study supports a general strategy for synthetic-data scaling whose benefits transfer across model architectures. On public benchmarks for mass spectrum-based structure elucidation, \acronym-full achieves state-of-the-art identification accuracy, substantially outperforming prior models. These results highlight a novel strategy for how imperfect forward simulation can find useful synthetic supervision around an unlabeled observation of interest to guide model adaptation and correction both at train and test time. \acronym code is publicly available at \url{https://github.com/coleygroup/SOUR}.

%find useful synthetic and adapt around an unlabeled observation of unknowns into synthetic supervision at 
%training time and to guide adaptation and correction at test time.
\end{abstract}

\section{Introduction}
\label{intro}
\begin{wrapfigure}{R}{0.52\textwidth}
\vspace{-30pt}
\vspace{-\intextsep}
\setlength{\abovecaptionskip}{2pt}
\setlength{\parskip}{0pt}
\centering
\includegraphics[width=\linewidth]{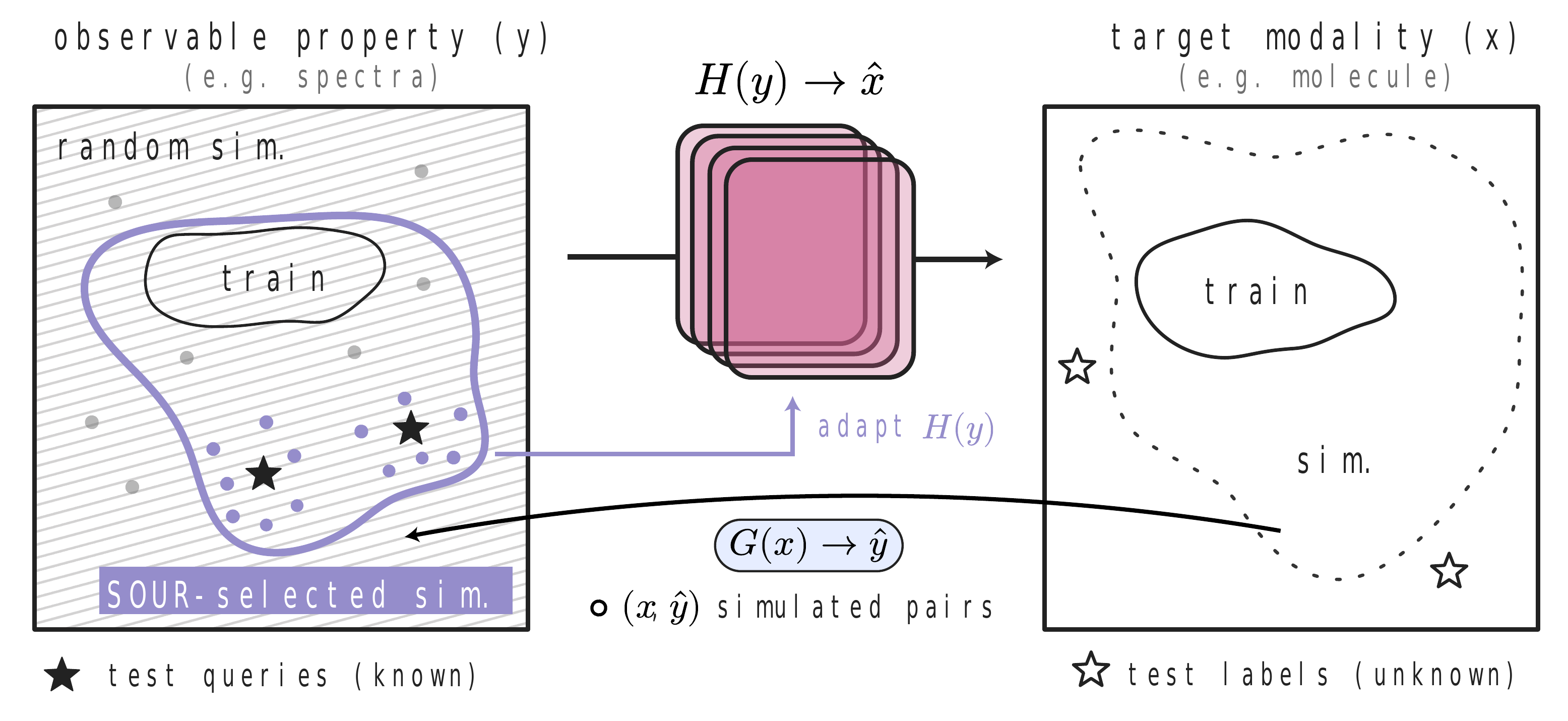}
\vspace{-15pt}
\caption{Overview of \acronym. When experimental training pairs are scarce, synthetic data augmentation with a forward model $G(x)$ can assist in inverse model $H(y)$ generalization. 
% Inverse models may not readily replicate the accuracy that forward models achieve in part due to easier inductive biases imposed; therefore, synthetic data augmentation offers one opportunity to relieve the bottleneck of limited experimental training datapoints. 
Uncurated sampling of synthetic data (`random sim.' hatching) generalizes poorly to new domains. We introduce a strategy for overcoming this bottleneck through efficient test-time adaptation: \acronym identifies and adapts to the synthetic data (`\acronym-selected sim.') deemed most relevant to the test queries (\ding{72}) (while avoiding use of the test labels [\ding{73}]).}
%We introduce a multi-stage recipe for leveraging synthetic data generated with a forward model $G(x) \to \hat{y}$ to improve inverse model $D(E(y)) \to \hat{x}$ components previously bottlenecked by scarce data (left), while calibrating other non-bottlenecked components to understand the synthetic-data-induced errors and utilize forward model feedback dynamically at test time (right).}
\label{fig:overview}
\vspace{-\intextsep}
\end{wrapfigure}

% the primary thesis to introduce? perhaps? is that a model trained on all structures does not outperform this MSG set; why, because perhaps the evaluation set is biased subsample of space
Scaling generative models increasingly relies on synthetic data, from language-model pretraining to instruction tuning~\citep{gunasekar2023textbooks,wang2023selfinstruct,kang2025synthetic}. It holds enormous potential in low-data regimes~\citep{Sennrich2015-pj}, which are prevalent in biology and chemistry: high-quality experimental annotations are scarce, while unlabeled sequences or small-molecule structures are abundant~\citep{dou2023smalldata,vanbreugel2024synthetic}. 
% i want to set up the asymmetry in physics/rules we have/get to benefit from in the scientific domains. or knowing one representation makes another representation easier, but not the inverse (if we want to constrain to just "representation" for elucidation purposes)

In these domains, certain inductive biases or physical constraints may help train models to perform the \textit{forward} task of mapping input structures/sequences to properties. %first-principles can reliably map inputs to properties, 
The \textit{inverse} problem of generating structures/sequences conditioned on desired properties tends to prove more challenging, in part because these inductive biases are harder to impose in this direction. % from observed or desired outputs is much less well defined. 
However, learned forward simulators can facilitate synthetic data generation for the inverse task. %% CWC note: need to fix the rest of the paragraph
As shown in Figure~\ref{fig:overview}, denoting
$
x \rightarrow  \hat{y}$ as the forward task and 
$y \rightarrow \hat{x}$ as inverse generation, 
\citet{hsu2022inversefolding} defined $x$ as the protein sequence and $y$ as its 3D structure, and trained protein inverse-folding models using AlphaFold-predicted structures. Parallel efforts in small-molecule structural elucidation, where %Similarly, in small-molecule structural elucidation, 
$x$ is the molecular structure and $y$ is the observed spectrum, e.g., a mass spectrum or an NMR spectrum, have similarly improved structure retrieval performance by augmenting training data with simulated spectra~\citep{goldman2023mist}. 
%or search initialization from a large simulated database ~\citep{manjrekar2026foam, Jin2026-ih}. 

% a mass spectrum reflects the molecule's inherent fragmentation properties.
% why did we decide on y = structure and x = spectrum if we are referring to this as the "inverse" tasK?

\begin{wrapfigure}[16]{l}{0.75\textwidth}
\vspace{-17pt}
\centering
\includegraphics[width=0.88\linewidth]{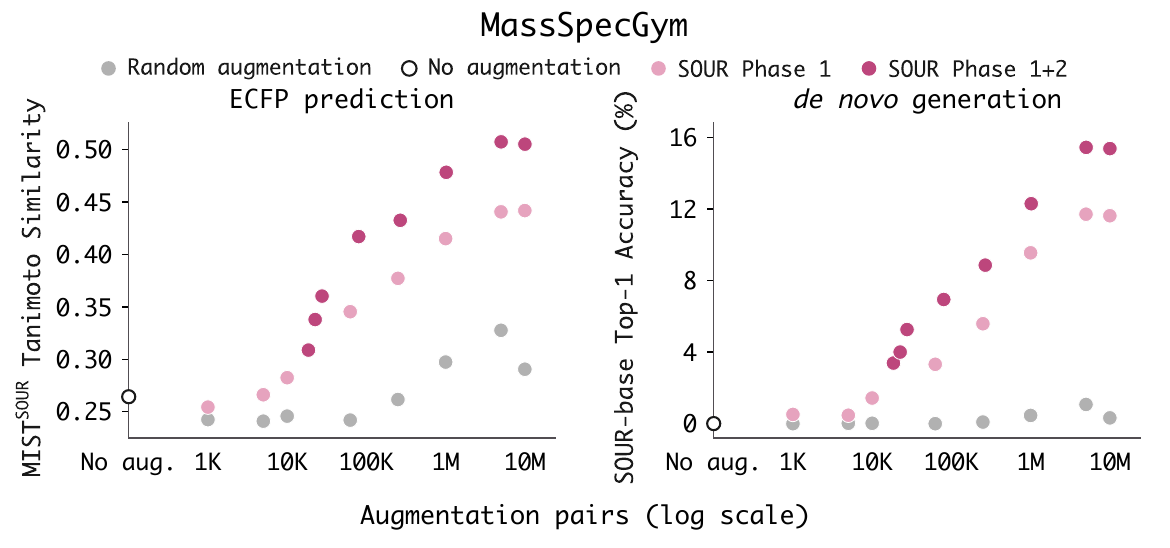}
\vspace{-16pt}
\caption{Query-conditioned synthetic data (\acronym) offers stronger, near-monotonic improvements in spectrum-to-fingerprint model performance (MIST), while randomly selected synthetic data provides only modest gains with unstable scaling trends. The modified \sourmist encoders plotted here augment the MIST \textit{No-aug.}\ encoder.}
\label{fig:scaling}
\end{wrapfigure}

% Although there is evidence that forward simulation models can learn physics-grounded principles~\citep{wang2025neural}, 
Yet, these models inevitably introduce approximation errors and provide uneven coverage of the underlying data distribution, both of which are inherited by the synthetic examples they generate. Naively increasing the amount of synthetic data used to train an inverse model does not necessarily improve performance. We observe this phenomenon in small-molecule structure elucidation, specifically when we augment an inverse mass spectrum-to-structure model, MIST~\citep{goldman2023mist}, trained on the MassSpecGym~\citep{bushuiev2024massspecgym} benchmark with a random selection of simulated data. As shown in Figure~\ref{fig:scaling} (gray markers), randomly selecting up to 10 million synthetic (structure, spectrum) pairs yields only marginal improvements in spectrum-to-structure performance. This observation motivates a more strategic approach to synthetic data selection that prioritizes examples that are most relevant to the target data. %However, no universal criterion exists for defining such relevance. 

%%%%%%%%%%%%%%
% just random but it would be interesting to see what amount of degeneracy you can introduce into GLACIER and see how much that affects this relevance.. i.e. model strength vs. "amt of data needed" 
In this work, we draw on the idea of test-time adaptation~\citep{Hardt2023-vd} to use the unlabeled target data distribution itself to guide the selection of relevant synthetic examples at test time, and pair this with train-time synthetic supervision. We investigate this opportunity in small-molecule structure elucidation from tandem mass spectrometry (MS/MS), though we note that these same observations are applicable to other scientific inverse problems. In MS/MS, collisions fragment a molecular ion, and the resulting fragments are measured as their mass-to-charge ratios ($m/z$) and relative intensities. A mass spectrum is therefore represented as a set of peaks, each defined by an $m/z$ value and an intensity. Recovering molecular structure from these peaks is central to identifying compounds from biological and environmental samples~\citep{bushuiev2024massspecgym,bushuiev2026dreams}. %Following the $x \xrightarrow{\text{Forward Simulation}} \hat{y}$ framework, f
Forward mass spectrum simulators~\citep{young2024massformer,murphy2023graffms,goldman2024iceberg,Wang2025-jn} predict mass spectra ($\hat{y}$) from molecular structures ($x$). Recent approaches combining explicit fragmentation modeling with geometric deep learning have improved prediction accuracy and generalization~\citep{young2025fragnnet,wang2025neural,wang2026glacier}.

For the inverse problem of \textit{de novo} generation, % which follows $y \xrightarrow{\text{Inverse Generation}} \hat{x}$, 
dominant strategies use encoder-decoder architectures via an intermediate molecular fingerprint representation learned from a mass spectrum and subsequent generation of molecular structures conditioned on that fingerprint~\citep{duhrkop2015csi, litsa2023spec2mol, bohde2025diffms, neo2025molforge, han2025msbart, bohde2026frigid, qin2026msanchor, zhao2026msgpt}. This decomposition enables large-scale decoder pretraining on molecule-only libraries since molecular fingerprints can be computed deterministically from structures; recent generative decoders have been pretrained on up to one billion molecules~\citep{bohde2026frigid}. However, the spectrum-to-fingerprint encoder remains a key bottleneck in overall performance~\citep{liu2026massspecgymwild}.%, yet as mentioned earlier (Figure~\ref{fig:scaling}, naive selection of simulated data 

To relieve this bottleneck caused by limited experimental annotations, %Although the 
forward simulators, although imperfect, can provide highly useful synthetic data for encoder training. In particular, when we prioritize learning from the examples that are most relevant to unlabeled target queries at test time, encoder performance improves substantially relative to random augmentation schemes (Figure~\ref{fig:scaling}, \acronym Phase 1 and Phase 1+2). 
However, using synthetic data for the encoder requires that the downstream decoder also adapt to upstream prediction errors in order to bridge the gap between deterministic Morgan fingerprint inputs introduced in pretraining and imperfect fingerprint predictions at test time. Beyond preparing the decoder for noisy fingerprint inputs in one-shot generation~\citep{stravs2022msnovelist}, we can further use forward simulation to provide the decoder with feedback during training. Specifically, we teach the decoder structural revision by comparing candidates' simulated spectra with the observed spectrum, to guide iterative refinement at test time.%to aid these bottlenecked encoders. However, the 

We incorporate these strategies into \textbf{\acronym}, 
{\textcolor[HTML]{958DCB}{\textbf{\underline{S}}}ynthetic {\textcolor[HTML]{958DCB}{\textbf{\underline{O}}}bservation-guided {\textcolor[HTML]{958DCB}{\textbf{\underline{U}}}pdates and {\textcolor[HTML]{958DCB}{\textbf{\underline{R}}}efinement, a framework that scales synthetic supervision via train- and test-time guidance leveraging unlabeled test queries. 
On the encoder side, at test time, we adapt MIST~\citep{goldman2023mist} to an unlabeled query $y$ by fine-tuning on the most \textit{spectrally similar} synthetic data $(x, \hat{y})$ retrieved from a simulated corpus of predicted spectra for the $\sim$100M PubChem library~\citep{kim2025pubchem}, then using the encoder's improved fingerprint predictions to select \textit{structurally similar} synthetic data for a second round of encoder adaptation. 
%The encoder learns in two phases. \emph{Spectral-side augmentation} retrieves relevant structures and simulates additional spectra with exact fingerprint labels. \emph{Fingerprint-side augmentation} uses the retrieved structures to infer fingerprint targets for the experimental queries themselves. The first phase selects useful synthetic inputs; the second learns directly from real spectra despite the absence of their structural annotations. 
%This construction connects synthetic-data scaling with test-time training and query-relevant data selection~\citep{sun2020ttt,hubotter2025sift}, and applies across spectral encoder architectures.
% should we say smth about the "imperfection" being somehow the selective synthetic scaling? not sure.. come back!
%We mid-train the decoder to accommodate imperfect encoding via perturbed fingerprints mimicking mistakes made by the synthetically-scaled encoder. 
% i am curious whether there are distinct bit shifts or just more uncertainity we observe in mist output in no-aug model vs tt-adapted model... hm

On the decoder side, at train time, we start with a pretrained fingerprint-to-structure decoder, then mid-train the model on 100M unlabeled structures with perturbed fingerprints matching calibrated encoder error rates. We further post-train it on synthetic \textit{refinement trajectories} where matched and unmatched peaks between simulated neighbor spectra and observed spectra provide fragment-level feedback to revise candidates and improve spectral consistency. At test time, the decoder iteratively refines generated candidates $\hat{x}$ using this feedback between its candidates' simulated spectra and the query $y$.
We use the recently developed spectral simulator GLACIER~\citep{wang2026glacier} to generate all synthetic data for this framework.

Our contributions are summarized as follows:
% \textbf{(1)~A systematic study of synthetic data for structure elucidation.} We analyze how simulation scale, data selection, and the use of synthetic supervision affect spectral encoding and downstream de novo generation.
% \textbf{(2)~In test-time, query-conditioned synthetic augmentation for spectral encoders.} 
%  %\item \textbf{In training, query-conditioned synthetic augmentation for spectral encoders.} 
%  At test-time, we utilize the input spectrum to collect spectral-side synthetic examples and construct fingerprint-side pseudo-labels. The strategy transfers across spectral encoder architectures and consistently improves \textit{de novo} generation across the evaluated molecular decoders.
% \textbf{(3)~Autoregressive decoder training that leverages iterative generation and forward-model guided correction.} We demonstrate how molecular pretraining, encoder-matched fingerprint perturbations, and fragment-aware matching information via GLACIER can readily aid decoder performance using a scalable, autoregressive architecture. With encoder augmentation and test-time correction, the resulting model achieves state-of-the-art identification accuracy on MassSpecGym and NPLIB1.
\textbf{(1)~A framework for train- and test-time synthetic-data scaling in inverse design problems.} We introduce \acronym, which combines train- and test-time guidance to adapt model components constrained by limited experimental data and refine downstream generation, scaling far more effectively than random synthetic augmentation. 
%The framework works in both bulk and single-query test settings.
% 2) Progressive expansion of synthetic data following test-time query. A dual phase strategy, Atlas + MIST -> MIST
% 3) Decoder
\textbf{(2)~A progressive synthetic augmentation scheme following test-time queries for spectral encoders.} Our two-phase strategy progressively expands query-relevant supervision through spectral-side retrieval and fingerprint-side pseudo-labeling. Spectral-side augmentation transfers across encoder architectures, and the adapted fingerprint predictions consistently improve downstream molecular decoders.
\textbf{(3)~An autoregressive decoder trained to accommodate prediction errors and refine molecular structures.} We extend large-scale molecular pretraining with synthetic supervision that teaches the decoder to handle imperfect encoder predictions, and revise candidate structures with forward-model-guided virtual refinement trajectories. At test time, forward-simulator feedback guides successive refinements of candidates.
\textbf{(4)~State-of-the-art MS/MS \textit{de novo} structure elucidation accuracy at competitive inference cost.} \acronym achieves state-of-the-art accuracy in both candidate retrieval and \textit{de novo} generation. The amortized overall inference cost of \acronym-full, including test-time synthetic-data generation and encoder training, is comparable to or lower than that of previous models such as FRIGID~\citep{bohde2026frigid} and MS-GPT~\citep{zhao2026msgpt}.

% make sure to mention compute efficiency too
% third contribution is application to MS/MS
% 2nd contribution is improvement to encoder

% \wrz{Are there specific reasons why the autoregressive model fits well for the synthetic-data scaling scheme? Trains faster with the large amount of synthetic data? Allow fragment-based reasoning traces not suitable for diffusion?}
 %mrm I tried to rephrase last contribution to address this, but hongxuan you can help edit that

\section{Related Work}
\label{related_work}

% probably the most important section 
% general synthetic data boosts a lot, also backtranslation
% inspired work in scientific domains, e.g. ESM-IF and inverse model dev in MS/MS

% What do we discuss that is not redundant from the intro?
% Utilizing synthetic data has helped address available data gaps in model training, including machine translation with back-translated sentence pairs~\citep{Sennrich2015-pj} and instruction tuning with model-generated instructions and responses~\citep{wang2023selfinstruct}. 
\textbf{Synthetic data for scientific inverse design problems.}
Synthetic data have become an important source of supervision for scientific inverse problems, including protein inverse folding~\citep{hsu2022inversefolding}, medical imaging~\citep{Unberath2018-cy}, and molecular structure elucidation. Their utility depends not only on simulator fidelity but also on how synthetic examples are selected and incorporated into learning; poorly curated or naively mixed synthetic data can degrade performance~\citep{gerstgrasser2024collapse,shi2025collapse}. Recent work has therefore explored more selective synthetic supervision, such as confidence-aware training in protein generation~\citep{daras2025ambient}. In spectroscopy-based small-molecule elucidation, physics-based simulators and learned forward models have been used to generate synthetic MS/MS, NMR, and other spectroscopic measurements for training inverse models~\citep{Alberts2024-kr}. These approaches, however, predominantly generate synthetic examples \emph{independently of the specific test query}. In contrast, we use the target spectrum to guide synthetic-data selection, which we find critical for scaling synthetic supervision in mass-spectrometry-based \textit{de novo} structure elucidation.

\textbf{Test-time adaptation and feedback-guided correction.}
Test-time adaptation updates model parameters using information available for a specific query~\citep{sun2020ttt}, with supervision from high-quality, query-relevant, or uncertainty-reducing examples~\citep{Hardt2023-vd,hubotter2025sift}. Separately, test-time scaling allocates additional inference compute to feedback and revision without necessarily updating model weights~\citep{snell2025testtime}, through iterative feedback~\citep{madaan2023selfrefine} or learned multi-turn correction~\citep{kumar2025score}.
In small-molecule elucidation, \citet{mismetti2025ttt} adapt a spectrum-to-SMILES model using neighboring spectra from a fixed training set. Forward-model feedback has also been used to retain candidates with high simulated spectral consistency~\citep{manjrekar2026foam} or selectively correct inconsistent substructures~\citep{bohde2026frigid}. FRIGID is closest to our test-time reasoning approach, but uses synthetic spectra only as inference-time feedback without model updates. In contrast, we use query-specific synthetic data as supervision for test-time training, extending synthetic data scaling from training to test time.

%For MS/MS, \citet{mismetti2025ttt} combine simulated pretraining with test-time tuning on experimental training spectra selected through fingerprint predictions. 

% we can cut guidance/steering, since we nor methods in MS/MS have really addressed this right?
%In scientific applications, property predictors can guide sampling, as demonstrated for discrete diffusion and flow models by \citet{nisonoff2025guidance}, including stability-guided protein inverse folding. 
% I think also that paper from teh workshop? 
% For inverse problems such as MS/MS-based structure elucidation, forward predictions can instead be compared with the observed spectrum. \citet{manjrekar2026foam} use this feedback for molecular graph optimization, and \citet{bohde2026frigid} localize inconsistent fragments for diffusion-based regeneration.

% i don't feel like following is necessary? 
%Generative molecular models learn chemical priors from structure collections for unconditional and conditional generation~\citep{gomezbombarelli2018automatic,noutahi2024safe,lee2025genmol}. 

\textbf{\textit{De novo} generation in MS/MS-based structure elucidation.}
Since \citet{stravs2022msnovelist} introduced the spectrum--fingerprint--molecule paradigm, subsequent work has largely followed this thread. DiffMS~\citep{bohde2025diffms} demonstrated non-zero \textit{de novo} accuracy on MassSpecGym, overcoming earlier pessimistic conclusions~\citep{le2020neuraldecipher}, while recent models~\citep{han2025msbart,bohde2026frigid,zhao2026msgpt} leverage pretraining on up to one billion structure--fingerprint pairs. Consequently, the spectrum-to-fingerprint encoder~\citep{duhrkop2015csi,goldman2023mist,kalia2025jestr} has emerged as a primary bottleneck, with imperfect retrieval performance limiting downstream generation~\citep{liu2026massspecgymwild}. Motivated by the long-standing success of spectral networking in MS/MS~\citep{van-der-Hooft2016-gf}, retrieval-based augmentation has improved forward spectrum prediction~\citep{Shahneh2024-jh,Wang2025-jn}. However, exploiting query-relevant molecular neighborhoods for \textit{de novo} elucidation, particularly in conjunction with learned forward oracles, remains comparatively underexplored.

\begin{figure}[htbp]
\vspace{-10pt}
  \centering
  % Minipage for the Image
  % \begin{minipage}[c]{0.70\textwidth}
  % \centering
  % \includegraphics[width=\textwidth]{assets/fig3_rev.pdf}
  % \end{minipage}%
  % \hfill
  % \begin{minipage}[c]{0.3\textwidth}
  \includegraphics[width=0.9\linewidth]{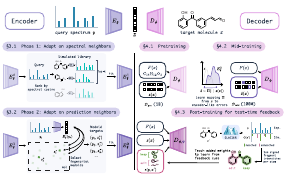}
  \vspace{-10pt}
    \caption{\acronym framework. Encoder $E_\theta$ maps query spectrum $y$ to fingerprint $z$, and decoder $D_\phi$ generates molecule $x$ (top). Left (encoder-side augmentation): Phase~1 ranks $G(\cdot)$-simulated spectra by cosine similarity and updates $E_\theta^0$ to $E_\theta^1$ on top-$k$ \textit{spectral} neighbors. Once the encoder improves, Phase~2 uses its fingerprint prediction $E_\theta^1(y_i)$ to find representative \textit{structural} neighbors (light green in `mol' space) and selects medoid pseudo-labels $z_i^\star$ (dark green) to update to $E_\theta^2$ on $(y_i, z_i^\star)$. Right (decoder-side augmentation): $D_\phi$ is pretrained on 1 billion molecules using only molecular formulae $F(x)$ and ground-truth fingerprints $z(x)$. Then, mid-training first observes the encoder error distribution $\Pi(\cdot \mid z(x))$ from $E_\theta^2$ (purple curve) and adapts $D_\phi$ on 100M molecules with perturbed fingerprints $\tilde{z}(x)$ (altered bits in purple). Post-training compares GLACIER-simulated $G(x')$ (`Sim.') to $y$ (`Exp.'), scoring atoms from matched (green) and unmatched (pink) GLACIER-identified fragments into `keep' and `edit' cues $e(y, x')$. Added weights $\psi$ in $D_{\phi,\psi}$ learn from this feedback for iterative test-time revision.}
    \label{fig:main}
  % \end{minipage}
\end{figure}
\vspace{-13pt}
\section{Scaling Synthetic Supervision for Spectral Encoding}
\vspace{-2pt}
\label{sec:ttt}
% what should this section say? motivating factor

%As we establish, t
% To relieve the bottleneck of model components that traditionally rely on experimental observations, we can train on synthetic data. 
We posit that selecting synthetic data points that are close to the test inputs can relieve the experimental data bottleneck more so than randomly selected synthetic data. 
% In the tandem mass spectrometry setting, the commonly-adopted fingerprint-based encoder-decoder architecture is thought to be bottlenecked by the the encoder, which translates spectra into fingerprints. %, is bottlenecked by experimental data. 
We generate a large synthetic library of predicted spectra, using all small molecule structures from PubChem, %, the largest library of observed molecules -- 
then select synthetic spectra that most resemble the test spectra in order to improve the spectrum-to-fingerprint encoder. In a second stage, predicted fingerprints for the test spectra are used to retrieve additional structurally-related synthetic data. %e can also take its estimation of the structure neighborhood to further augment synthetic data on a different dimension.  
Throughout this process, test queries' ground truth fingerprints or structures are never used to score retrieval candidates, identify the best representatives, compute training losses, or serve any purpose other than final performance evaluation.

% It follows that training a model on synthetically generated data might improve spectral encoders that are bottlenecked by the relative scarcity of labeled experimental data. Yet, empirically, training a model on simulated spectra toward the scale of the entire PubChem database only marginally improves this performance (\ref{fig:scaling}).

%While this first step requires building an entire synthetic spectrum library for fast consultation of spectral matching, we posit that a query spectrum, or set thereof, can usefully prioritize which molecules are the most informative to learn from. 

%An unlabeled spectrum provides a reference for selecting synthetic training examples from a large molecular library.

% We first retrieve molecules by spectral agreement and train the encoder on their simulated spectra with exact fingerprints. We then combine spectral agreement with the resulting, improved fingerprint predictions to identify representative structure datapoints for the experimental queries themselves.

Let $\mathcal D_{\text{real}}=\{(y_j,z(x_j))\}_{j}$ contain labeled training spectra (to distinguish from synthetic data selections), and let $\mathcal Q=\{(y_i,F_i,a_i,u_i)\}_{i=1}^n$ be a set of unlabeled queries. Each query comprises a spectrum $y_i$ with known molecular formula $F_i$, adduct $a_i$, and acquisition conditions $u_i$ (e.g., collision energy, instrument type). For molecule $x$, we can deterministically compute its radius-2 Morgan fingerprint $z(x)\in\{0,1\}^d$, with $d=4096$~\citep{rogers2010ecfp}; we write $z$ when the molecule is clear from context. We adopt GLACIER~\citep{wang2026glacier} as a spectral simulator, denoted as $\hat{y} = G(x;a,u)$, which first performs bond-breaking predictions then predicts the intensities of each fragment predicted. 
While our strategy supports any choice of spectral encoder $E_\theta$, we demonstrate the majority of our experiments on MIST~\citep{goldman2023mist}, which produces a $d$-dimensional fingerprint 
% Make flexible to admit any other spectral encoder, but can specify MIST 
% The encoder and its fingerprint readout produce 
$\hat{z} = E_\theta(y)\in[0,1]^d$, reflecting a set of per-bit predicted probabilities. These continuous fingerprint vectors are rounded to 0 or 1 based on a validation-set calibrated threshold, so that a discrete set of on-bits can be passed on to the choice of molecular decoder. We denote the starting encoder weights before any \acronym-based augmentation as $E^0_\theta$; the weights following the two phases of encoder adaptation are denoted by $E^1_\theta$ and $E^2_\theta$. 
% Should we denote y_1, y_2,? 

\subsection{Phase 1: Spectral-side synthetic augmentation}
\label{sec:synthetic}
% more motivations 
%An MS/MS spectrum and its acquisition conditions help constrain the space of plausible molecular structures, allowing spectral similarity to guide the selection of relevant molecules for synthetic training. 
To assemble the first set of molecule-spectrum pairs $\mathcal D_\text{Phase 1}$ to train Phase 1, we first include all labeled training molecule-spectrum pairs $\mathcal D_{\text{real}}$, as well as $K_\text{nbr}$ greedily selected fingerprint neighbors of each labeled training molecule $\mathcal D_{\text{nbr}}$ defined as 
\begin{equation}
 \mathcal D_{\text{nbr}}
 =\bigcup_{(y_j,z_j)\in\mathcal D_{\text{real}}}
 \bigl\{(G(x;a_j,u),z(x)):\ x\in\operatorname*{TopK_{\text{nbr}}}_{x\in\mathcal P}\,T\bigl(z(x),z_j\bigr), u\in\Omega_j\bigr\},
 \label{eq:train-neighbors}
\end{equation}
where $\mathcal P$ is the PubChem library, $T$ is the Tanimoto similarity, and $\Omega_j$ is a set of acquisition settings that keeps the instrument of the anchor spectrum but varies the collision energy over $\{10, 20, 30, 40, 50\}$~eV; $K_{\text{nbr}}$ is set per dataset so that $\mathcal{D}_{\text{nbr}}$ contains about one million distinct structures ($K_{\text{nbr}}=70$ for MassSpecGym and $291$ for the smaller NPLIB1 training set) (Appendix~\ref{app:sources}).

For each query $y_i$, we retrieve $K_{\text{qry}}$ library structures within $\delta$ of its neutral
precursor mass $m_i$ whose simulated spectra, under the query's acquisition conditions,
best match the query spectrum:
\begin{equation}
 \mathcal R(y_i)=\operatorname*{TopK_\text{qry}}_{x\in\mathcal P,\ |m(x)-m_i|\leq\delta}
 s_{\text{spec}}\bigl(y_i,G(x;a_i,u_i)\bigr),
 \label{eq:query}
\end{equation}

where $s_{\text{spec}}$ is the cosine similarity between spectra binned at a resolution of 0.1~$m/z$. A spectrum is predicted for each retrieved structure with the query's adduct and instrument, sweeping over the aforementioned range of collision energies specified by $\Omega_i$:
\begin{equation}
 \mathcal D_{\text{qry, spec}}(\mathcal Q)
 =\bigcup_{i=1}^{n}\bigl\{(G(x;a_i,u),z(x)):\ x\in\mathcal R(y_i),\ u\in\Omega_i\bigr\}.
 \label{eq:query-synthesis}
\end{equation}

% is the following useful? 
% This definition of $D_{\text{qry, spec}}$ allows overlapping molecules and acquisition conditions to be shared across queries in the bulk setting. 
% Each simulated spectrum is paired with the exact fingerprint of its source molecule, while overlapping molecules and acquisition conditions allow simulations to be shared across queries. 
%% MRM 11/9: Does this sentence really add anything? Maybe we can discuss for single vs. bulk? % With large-scale query-based retrieval and augmentation, synthetic supervision can provide comprehensive coverage of the chemical space and fragmentation patterns relevant to the observed queries. 

These query-relevant neighbors contribute the bulk of $\mathcal D_{\text{Phase 1}}$, defined as $\mathcal D_{\text{real}} \cup \mathcal D_{\text{nbr}} \cup \mathcal D_{\text{qry, spec}}$. 

Finally, to improve the augmentation quality, we randomly drop peaks and perturb peak intensities, denoted $\tilde y\sim\mathcal A(y)$. To update the base encoder $E_\theta^{0}(y)$, we minimize
\begin{equation}
 \mathcal L_{\text{Phase 1}}(\theta;\mathcal Q)
 % \mathbb E_{(x,z)\sim\mathcal D_{\text{Phase 1}}}
 =\mathbb E_{(y,z) \sim \mathcal D_{\text{Phase 1}}}\, \mathbb E_{\tilde y\sim\mathcal A(y)}
 \big[\ell_{\text{fp, Phase 1}}(E_\theta(\tilde y),z)\big].%,
%  \qquad \sum_s w_s=1,
 \label{eq:representation}
\end{equation}
This Phase 1 fingerprint loss $\ell_{\text{fp, Phase 1}}$ combines cosine and soft Tanimoto distances (Appendix~\ref{app:encoder_objective}). Training with this loss produces an updated encoder $E_\theta^{1}(y)$. 

\subsection{Phase 2: Fingerprint-side synthetic augmentation}
\label{sec:pseudo}

After Phase 1 training, the updated encoder's predictions are far closer to the true fingerprints of the queries. %This presents an opportunity to additionally consult synthetic data that resemble these predictions, which would otherwise be more weakly beneficial with the weaker base encoder. 
This enables retrieving other library molecules whose fingerprints resemble these predictions, which would otherwise be less informative with the weaker base encoder. 
Within the same mass window as Eq.~\ref{eq:query}, we therefore use the predicted fingerprint for each query spectrum, $E^1_\theta(y_i)$, to retrieve additional unlabeled molecules on the basis of fingerprint similarity: % ; these are artificially labeled by $G(\cdot)$. % combines these two signals to construct fingerprint targets for the observed queries and trains the encoder directly on these experimental spectra. After Phase 1, the encoder provides a second retrieval signal: a probabilistic fingerprint prediction for the query. 
\begin{equation}
    \mathcal F(y_i)=\operatorname*{TopK}_{x\in\mathcal P,\ |m(x)-m_i|\leq\delta} T\bigl(E^1_\theta(y_i),z(x)\bigr),
\end{equation}
using the soft (unrounded) Tanimoto similarity $T$, then fuse this ranking with the spectral rankings $\mathcal R(y_i)$ calculated by Eq.~\ref{eq:query} by equal reciprocal-rank fusion (RRF):
$
 rr_i(x)=\frac{1}{\kappa+r_{\text{spec},i}(x)}
       +\frac{1}{\kappa+r_{\text{fp},i}(x)},
$
where $r_{\text{spec},i}$ and $r_{\text{fp},i}$ are the ranks of $x$ in $\mathcal R(y_i)$ and $\mathcal F(y_i)$, a term is zero if $x$ is absent from that list, and $\kappa$ is the standard RRF constant~\citep{cormack2009reciprocal}. From these leading fused candidates, we identify a fingerprint medoid of the top $K_{\text{med}}$ fused candidates $x_{i,1},\ldots,x_{i,K_{\text{med}}}$ (ordered by $rr_i$), with a small bonus $\eta$ for higher fused rank: $z_i^\star=z(x_{i,k^\star})$, where $k^\star=\argmax_{k}\,\bigl[(K_{\text{med}}-1)^{-1}\sum_{k'\neq k}T(z(x_{i,k}),z(x_{i,k'}))+\eta/k\bigr]$. 
We then pseudo-label each experimental query with this fingerprint medoid, $\mathcal D_{\text{qry, fp}}(\mathcal Q)=\{(y_i,z_i^\star)\}_{i=1}^n$. Performance is not sensitive to the exact rank-fusion or medoid settings, which remain fixed across datasets without per-benchmark tuning (Appendix~\ref{app:encoder}).
% The pseudo-label $z_i^\star$ is the selected molecule's fingerprint, so target selection accounts for similarity among the retrieved structures as well as their ranks.

% This produces a second supervision set, $\mathcal D_{\text{fp}}(\mathcal Q)=\{(x_i,z_i^\star)\}_{i=1}^n$, where the shared-encoder recipe uses $z_i^\star$. 
We obtain the second-phase encoder $E_\theta^{2}$ by minimizing the following objective over these pairs as well as the original labeled training corpus:
\begin{equation}
 \begin{aligned}
 \mathcal L_{\text{Phase 2}}(\theta;\mathcal Q)
 &=
 \mathbb E_{(y_i, z_i^\star) \in \mathcal D_{\text{qry, fp}}(\mathcal Q)}
 \mathbb E_{\tilde y_i\sim\mathcal A(y_i)}
 [\ell_{\text{fp, Phase 2}}(E_\theta(\tilde y_i),z_i^\star)]\\
 &\quad+\lambda_{\text{real}}\,
 \mathbb E_{(y,z)\in \mathcal D_{\text{real}}}\mathbb E_{\tilde y\sim\mathcal A(y)}
 [\ell_{\text{fp, Phase 2}}(E_\theta(\tilde y),z)],
 \end{aligned}
 \label{eq:adapt}
\end{equation}
with all spectra also being perturbed as $\tilde y\sim\mathcal A(y)$ for further augmentation. $\ell_{\text{fp, Phase 2}}$ represents the simpler fingerprint loss used for this phase, which only uses soft Tanimoto distance (Appendix~\ref{app:encoder_objective}): $\ell_{\text{fp, Phase 2}}(E_\theta(y),z) = 1-T(E_\theta(y),z)$.

% Spectral-side augmentation expands the inputs for which exact structural labels are available. Fingerprint-side augmentation supplies inferred labels for augmented views of the experimental queries, reducing reliance on the simulator's approximation of those inputs. A single inferred target can supervise many peak-dropped views of a query without requiring further forward simulations.

%%% CWC has added comments up to here (10/14/2026 @ 11 pm)

\subsection{Encoder architectures and test-time demonstrations}
\label{sec:adaptation-modes}
% As previously noted, since 
While our strategy admits any spectral encoder, we use MIST~\citep{goldman2023mist} as our main spectral encoder due to its empirical scalability and denote its augmented version by \sourmist. We also demonstrate our same query-conditioned adaptation strategy to augment several other spectral encoders, including MVP~\citep{chen2026mvp} and FLARE~\citep{chen2026flare} using their respective representations and training objectives; we denote these variants by MVP$^{\acronym}$ and FLARE$^{\acronym}$. Appendix~\ref{app:encoder-transfer} describes the inputs and prediction targets, as well as detailed training implementations for these architectures.

% MRM: I think the story has gotten a little occluded here, need to fix
Data augmentation is most convenient when using all query spectra simultaneously to train one shared encoder that is aligned with the overall test set. This augmentation can alternatively be performed on a per-sample basis, $|\mathcal Q|=1$, to yield one encoder per query spectrum. 
%For benchmark evaluation, we pool query-conditioned supervision to train one shared encoder.
%The same construction also supports spectra arriving individually through single-query adaptation with $\mathcal Q=\{x\}$. 
In this setting, we use a shared pretrained base encoder and fine-tune separate encoder models for each query spectrum, with no parameter transfer between queries. We denote this setting by \sourmist (single-query). Table~\ref{tab:per-sample-audit} reflects that both settings yield comparable performance. %, suggesting that our strategy remains effective without pooling across query spectra, even though pooled queries could in principle provide complementary evidence. 
% Therefore, only to simplify the adaptation budget, w
We therefore report all major results on the pooled-query adapted encoders as this incurs less total computational cost. 
% going to comment out because current table on Tani shows mixed results
%An individual spectrum may not distinguish molecules with similar fragmentation patterns, and its retrieved examples can cover a narrower chemical region than those pooled across queries.
Appendix~\ref{app:retrieval} specifies the initialization, data mixtures, and update budgets.

\section{Scaling Synthetic Supervision for Molecular Generation}
\label{sec:decoder}
% This section generally feels a bit repetitive? What is the insight here?
Following recent work on scaling fingerprint-to-structure decoder pretraining~\citep{bohde2026frigid,zhao2026msgpt}, we first pretrain an autoregressive decoder on large molecule-only collections with structure-derived formulae and fingerprints. This pretraining step does not expose the decoders to any synthetic data, which makes them sensitive to errors provided by the upstream encoders adapted on the imperfect synthetic data. Therefore, we additionally train the decoder on data mimicking the distribution of imperfect fingerprints that the encoder generates from experimental training spectra; this enables more robust decoding of experimental or synthetic inputs. 
%Because we scale the decoder on imperfect synthetic data, we additionally prepare the decoder to leverage synthetic supervision as well, by learning to generate structures from imperfect fingerprints and revise candidates using physics-grounded spectral feedback. 
%ynthetic supervision to prepare the decoder to generate from imperfect fingerprints and . 
%We then mid-train it on fingerprints perturbed according to measured encoder errors and 
% Needs transition/motivation? 
We finally post-train the decoder on virtual refinement trajectories, using forward simulation to turn discrepancies between simulated and observed spectra into supervision for structural correction. All three stages of decoder training exclude exact matches to test structures to prevent data leakage but do not forbid the inclusion of close analogs or impose a structure similarity cutoff. 

\subsection{Decoder pretraining on unlabeled molecular structures}
\label{sec:pretrain}

We derive the formula and fingerprint directly from each molecular structure, allowing pretraining to use molecule-only collections without paired experimental spectra. We represent each molecule as a SAFE sequence $x=(x_1,\ldots,x_L)$, including its end token~\citep{noutahi2024safe}. The \acronym decoder $D_\phi$ is a transformer decoder with the input constructed to accept conditioning formula and active fingerprint bit tokens, trained with
\begin{equation}
 \mathcal L_{\text{pre}}(\phi)
 =-\mathbb E_{x\sim\mathcal D_{\text{mol}}} \left[  \sum_{\ell=1}^{L}
 \log D_\phi(x_\ell\mid F(x),z(x),x_{<\ell}) \right].
 \label{eq:pretrain}
\end{equation}
We supervise only the molecular sequence and end token, masking the conditioning prefix in the loss. In our experiments, we define $\mathcal D_\text{mol}$ to be the SAFE-GPT dataset, totaling 1.1 billion molecules~\citep{noutahi2024safe} excluding all test structures (Appendix~\ref{app:sources}). 
% CWC: Should we say what molecules we actually use here? And define D_mol notation

\subsection{Decoder mid-training on imperfect fingerprints}
\label{sec:midtrain}
While decoder pretraining uses ground-truth structural fingerprints, $\{z(x)\}$, we expect the encoder to produce imperfect fingerprints that omit active bits or include inactive ones. These imperfect fingerprint predictions create a misalignment between train-time and inference-time decoder conditioning. We therefore %can omit active bits or predict spurious ones, thanks to spectral-fingerprint imperfect patterns introduced by synthetic supervision. We
align the decoder input to match the expected error rates of the \acronym-augmented encoder's predicted fingerprints in the molecular corpus, as estimated from encoder 
%perturb fingerprints in the molecular corpus using error rates estimated from encoder 
predictions on labeled, non-synthetic spectra ($\mathcal{D_{\text{real}}}$). For each bit $j$ and rounding threshold setting $\tau_r$ across $R = 20$ evenly spaced values in $[0.07, 0.24]$, let $\alpha_{rj}$ and $\beta_{rj}$ denote the calibrated probabilities of retaining an active bit and activating an inactive bit, respectively, as calculated from $\{E^2_\theta(y), z(x): x, y \in \mathcal D_{\text{real}}\}$. We estimate these rates on training spectra and calibrate them on validation spectra. We retain the exact fingerprint with probability $\rho$. Otherwise, we uniformly sample $r$ once per molecule and perturb its bits independently. % CWC moved this sentence but did not change
The resulting perturbation distribution is
\begin{equation}
 \Pi(\tilde z\mid z)=\rho\,\mathbf 1\{\tilde z=z\}
 +\frac{1-\rho}{R}\sum_{r=1}^{R}\prod_{j=1}^{d}
 \operatorname{Bern}\!\left(\tilde z_j;z_j\alpha_{rj}+(1-z_j)\beta_{rj}\right),
 \label{eq:midtrain-corruption}
\end{equation}
where $\operatorname{Bern}(\cdot;p)$ is the Bernoulli probability mass function, defined per-bit to
%Here, \(\delta_z\) is a point mass at the original fingerprint \(z\), and for each bit, \(\operatorname{Bern}(\tilde z_j; z_j\alpha_{rj}+(1-z_j)\beta_{rj})\) denotes the Bernoulli probability $\tilde z_j$, with success probability \(z_j\alpha_{rj}+(1-z_j)\beta_{rj}\) to 
incorporate separate perturbation probabilities for $\alpha_{rj}$ and $\beta_{rj}$. 
Keeping the molecular target unchanged, mid-training minimizes
\begin{equation}
 \mathcal L_{\text{mid}}(\phi)
 =-\mathbb E_{x\sim \mathcal{D}_\text{mid}} \,\mathbb{E}_{\tilde z\sim \Pi(\cdot\mid z(x))}
 \left[ \sum_{\ell=1}^{L}\log D_\phi(x_\ell\mid F(x),\tilde z,x_{<\ell}) \right].
 \label{eq:midtrain}
\end{equation}
We apply this corrective mid-training procedure, defining $\mathcal D_{\text{mid}}$ as 100 million molecules (excluding test structures) uniformly downsampled from the SAFE-GPT dataset. 
% Do we actually train additionally on synthetic molecules too?
%We can therefore train the decoder on imperfect fingerprints for molecules without measured spectra. 
Appendix~\ref{app:midtrain} details the full calibration procedure and training settings.

% change trajectories to something else 
\subsection{Decoder post-training on refinement trajectories}
\label{sec:posttrain}

To further account for mistakes the decoder might make in generating candidate structures, we sample virtual refinement trajectories as supervised correction steps. 
For a labeled training pair $(y,x)$ with adduct $a$ and conditions $u$, we retrieve a plausible but incorrect alternative $x'$ from the fingerprint neighborhood of $x$. We match the peaks of its simulated spectrum $G(x';a,u)$ to $y$ and score each atom of $x'$ by the intensities of matched minus unmatched simulated fragments (as provided from GLACIER) containing it. The feedback $e(y,x')$ tokenizes the lowest- and highest-scoring positions as edit and keep cues, together with unexplained observed peaks (Appendix~\ref{app:decoder}).
Conditioned on the formula $F$, predicted fingerprint $\hat z=E_\theta(y)$, candidate $x'$, and feedback $e(y,x')$, the decoder predicts the corrected structure $x$:
\begin{equation}
 \mathcal L_{\text{corr}}(\psi)
 =-\mathbb E_{(y,x,x')}
 \log D_{\phi,\psi}\!\left(x\mid
 F,\hat z, x', e(y,x')\right).
 \label{eq:correction}
\end{equation}
To accommodate these new inputs, we introduce two appended transformer blocks and feedback-token embeddings, denoted by trainable correction parameters $\psi$, to the decoder architecture while freezing all other mid-trained weights. We implement an auxiliary loss that increases likelihood for accurate correction cues over cues constructed to be faulty, such that model training is encouraged to directly discriminate genuinely helpful feedback from misleading ones. 
%An auxiliary loss encourages higher likelihood for the same corrected sequence under the original feedback than under a control with reversed correction cues. 
% Feedback suggests where to revise the candidate, while the decoder generates a complete molecular sequence without fixed edit constraints. 
Appendix~\ref{app:decoder} details the synthetic data and objective.

\subsection{Iterative correction at test time}
\label{sec:inference}
% do we have any insights on the the "dstribtuional alignment" application for this.. more forward model consultation... 
Given the known molecular formula and encoder's fingerprint prediction $\hat{z}$, the decoder generates an initial pool of $K=50$ candidates via beam search. We simulate up to the top eight candidates with GLACIER, compare their spectra with the observed query, and use the resulting feedback to generate revisions. We also simulate the revised candidates, then rank them together with the original pool using a linear combination of normalized beam rank, spectral entropy distance $d_{\text{spec}}(y, G(x))$ (normalized Jensen--Shannon divergence), fingerprint Tanimoto distance $1 - T(\hat{z}, z(x))$, and a scalar offset $b_{\text{rev}}\mathbf{1}\{x\text{ is revised}\}$ ($0$ on MassSpecGym, $-0.05$ on NPLIB1). Further rounds use the same observed spectrum to compute feedback for the current candidates. Decoder parameters remain fixed throughout. Details of generation and the ranking calculations are given in Appendix~\ref{app:inference}.

\suppressfloats[t]

\section{Experiments}
\label{sec:experiments}

\subsection{Benchmarks and evaluation setup}
\label{sec:exp-setup}
Following prior work, we evaluate on MassSpecGym and NPLIB1 and focus on the setting where molecular formula is provided~\citep{bushuiev2024massspecgym, goldman2023mist}. % for simplicity. 
% Should we elaborate on massspecgym improvements?
We evaluate (a) encoder improvements, by measuring Tanimoto similarity of predictions and candidate retrieval; as well as (b) decoder improvements via \textit{de novo} evaluation, including exact structure recovery and generated structures' fingerprint similarities. To demonstrate our encoder augmentation strategy, we focus on three different comparisons: (1) \sourmist versus MIST without synthetic data augmentation or with randomized-structure augmentation; % different base training repertoires; 
(2) \sourmist adaptation considering all query spectra simultaneously versus independent single-query adaptation; and (3) additional evaluations of the encoder-based spectrum-side augmentation strategy with other encoders, namely MVP and FLARE.
In all settings, GLACIER is only trained on the provided labeled training datapoints; and all simulated (structure, spectrum) pairs or unlabeled structures used during training exclude test structures.
%Simulators are trained on the corresponding labeled training split. Query spectra guide adaptation, while their structural labels are excluded from optimization. 
Further details on data splits, exclusions, and metric definitions are provided in Appendix~\ref{app:selection}.

To demonstrate the strength of our error- and feedback-adapted decoder over other previous decoders, we consider a fourth evaluation setting where we fix the choice of encoder model to measure the benefit of our decoder (Table~\ref{tab:denovo-baselines}). To address previously identified errors~\citep{liu2026massspecgymwild} in MIST's latest checkpoint for two recent MIST-dependent models, FRIGID and MS-GPT, we reimplement both using two separate MIST encoders first augmented with query-independent structure pairs, utilizing 4 million structures for MassSpecGym and 2 million structures for NPLIB1. For shorthand, we refer to these base models jointly as MIST \textit{4M/2M-aug.}\ (details in Appendix~\ref{app:mist-versions}). This reimplementation does not change the relative ranking on benchmarks and was confirmed by the original authors.

%This addresses the inherited attention-mask bug, checkpoint reproducibility, and invalid agumentation standard issues documented in prior work \citep{bohde2026frigid,liu2026massspecgymwild}. 
%We further explain these adjusted protocols and the training of \textit{4M/2M-aug.}\ MIST in Appendix~\ref{app:mist-versions}.% explains the common protocol and the dataset-specific legacy MIST training recipes.

\vspace{-5pt}
\subsection{Improvements to spectral encoding evaluated through fingerprint similarity and retrieval performance}
\label{sec:exp-encoder}
% goals:
% core target is improved from fingerprint 
% Three parts:
% Fingerprint objective improves.  
% Difference is observed but you can still improve bump with single-query...
%retrieval is good. 
\textbf{\acronym augmentation efficiently improves core fingerprint reconstruction objective.}
We first
\begin{wraptable}[16]{l}{0.6\textwidth}
\vspace{-10pt}
\setlength{\abovecaptionskip}{0pt}
\caption{Fingerprint Tanimoto similarity measures of encoders; $\dagger$ indicates experiments run with a representative subset of 1,000 queries; all other experiments use full test sets (NPLIB1: $n=819$, MassSpecGym: $n=17{,}556$). We denote \sourmist as the MIST \textit{No-aug.}\ encoder with \acronym-based augmentation.}
\label{tab:per-sample-audit}
\centering
\footnotesize
\setlength{\tabcolsep}{1pt}
\begin{tabular*}{\linewidth}{@{\extracolsep{\fill}}lcc@{}}
\toprule
& \multicolumn{2}{c}{Mean Tanimoto Similarity} \\
\cmidrule(lr){2-3}
\multicolumn{1}{c}{Encoder} & NPLIB1 & MassSpecGym \\
% \cmidrule(lr){2-3}\cmidrule(lr){4-5} Setting & \shortstack{Mean\\Tani} & $\Delta$ (\%) & \shortstack{Mean\\Tani} & $\Delta$ (\%) \\
\midrule
1. MIST \textit{No-aug.}\ & 0.468 & 0.264 \\
 \quad + \acronym \textcolor{gray}{\scriptsize(single-query)} & 0.495 (+5.58\%)  &  0.352 (+34.15\%)$^{\dagger}$ \\
  \quad \makecell[l]{ + \acronym \textcolor{gray}{\scriptsize(bulk-query)} \\\quad (\sourmist)} & \textbf{0.606 (+29.49\%)} & 0.527 (+99.62\%) \\
\midrule
2. MIST \textit{4M/2M-aug.}\  & 0.533  & 0.433  \\
 \quad + \acronym \textcolor{gray}{\scriptsize(single-query)} & 0.563 (+5.64\%)  & \textbf{0.535 (+23.88\%)$^{\dagger}$} \\
 % \quad + \acronym \textcolor{gray}{\scriptsize(bulk-query)} & ??  & ?? \\
 \bottomrule
\end{tabular*}

% \begin{tabular*}{\linewidth}{@{\extracolsep{\fill}}lcccc@{}}
% \toprule
% & \multicolumn{2}{c}{NPLIB1} & \multicolumn{2}{c}{MassSpecGym} \\
% \cmidrule(lr){2-3}\cmidrule(lr){4-5}
% Setting & \shortstack{Mean\\Tani} & $\Delta$ (\%) & \shortstack{Mean\\Tani} & $\Delta$ (\%) \\
% \midrule
% MIST \textit{No-aug.}\ \textcolor{gray} & 0.468 & & 0.264 & \\
% \quad + \acronym$^{\dagger}$ \textcolor{gray}{\scriptsize(single-query)} & 0.495 & +5.58 & 0.352 & +34.15 \\
% \addlinespace
% MIST \textit{4M/2M-aug.}\ & 0.533 & & 0.433 & \\
% \quad + \acronym$^{\dagger}$ \textcolor{gray}{\scriptsize(single-query)} & 0.563 & +5.64 & 0.535 & +23.88 \\
% \midrule
% \sourmist & 0.606 & & 0.527 & \\
% \bottomrule
% \end{tabular*}
% \vspace{-\intextsep}
\end{wraptable}
 report the improvements of the \acronym synthetic data adaptation strategy on the spectral encoders tested. First, we evaluate the MIST fingerprint reconstruction accuracy, as measured by Tanimoto similarity. We observe our two-stage, query-driven alignment of the encoder model, \sourmist, drastically improves the prediction objective of fingerprint reconstruction, rising to 0.606 and 0.527 Tanimoto similarity on NPLIB1 and MassSpecGym, respectively, reflecting improvements of 29.49\% and 99.62\% over MIST \textit{No-aug.}\ (and 13.70\% and 21.71\% over MIST \textit{4M/2M-aug.}; Table~\ref{tab:per-sample-audit}). %Comparing the relative strengths of both training phases, we observe that the second, fingerprint-side augmentation phase assists \sourmist improvements more in MassSpecGym due to the design of the graph-edit split. 

\textbf{Adaptation to a single query maintains performance.} %\acronym can also adapt to an individual measurement, training an encoder with roughly 1000 neighbors from that query's neighborhood. 
\label{sec:exp-per-sample}
Starting from MIST \textit{4M/2M-aug.}, single-query adaptation reaches comparable fingerprint Tanimoto similarities of 0.563 on NPLIB1 and 0.535 on a representative subset of the MassSpecGym test set, improving over the paired baselines by 5.64\% and 23.88\% (Table~\ref{tab:per-sample-audit}). The MIST \textit{No-aug.}\ comparisons also show gains from a weaker initialization. While a single query might offer more custom retrieval evidence than a wide range of spectra, shared adaptation can pool information across related measurements and amortize total training cost. Switching one option for another trades off little performance. 
% Other test settings where totals vary or compute constraints may therefore motivate the empirical prioritization of one method over another, with little tradeoff in performance.

\begin{table}[h]
\vspace{-13pt}
\caption{Formula-known retrieval on MassSpecGym. Hit rates are percentages; MCES@1 is the mean top-candidate MCES distance. Parentheses give 99.9\% BCa intervals with 20,000 resamples. Baseline results are from \citet{liu2026massspecgymwild}. See Appendix~\ref{app:encoder-transfer} for details.}
\label{tab:encoder-audit}
\centering
\footnotesize
\setlength{\tabcolsep}{2pt}
\begin{tabular*}{\textwidth}{@{\extracolsep{\fill}}lcccc@{}}
\toprule
Encoder / setting & Hit rate@1 $\uparrow$ & Hit rate@5 $\uparrow$ & Hit rate@20 $\uparrow$ & MCES@1 $\downarrow$ \\
\midrule
DeepSets & 4.42 {\scriptsize (3.92--4.97)} & 14.46 {\scriptsize (13.58--15.36)} & 30.76 {\scriptsize (29.67--31.93)} & 15.04 {\scriptsize (14.89--15.19)} \\
Fingerprint FFN & 5.09 {\scriptsize (4.57--5.66)} & 14.69 {\scriptsize (13.83--15.56)} & 31.97 {\scriptsize (30.86--33.10)} & 14.94 {\scriptsize (14.79--15.09)} \\
DeepSets + Fourier & 6.56 {\scriptsize (5.95--7.16)} & 16.46 {\scriptsize (15.58--17.35)} & 33.46 {\scriptsize (32.39--34.59)} & 14.14 {\scriptsize (13.98--14.31)} \\
\midrule
% JESTR & 11.82 {\scriptsize (11.03--12.68)} & 33.48 {\scriptsize (32.33--34.68)} & 61.46 {\scriptsize (60.21--62.63)} & 11.71 {\scriptsize (11.54--11.87)} \\
% \acronym-JESTR & 12.52 {\scriptsize (11.69--13.35)} & 32.70 {\scriptsize (31.57--33.89)} & 60.00 {\scriptsize (58.80--61.25)} & 11.75 {\scriptsize (11.58--11.93)} \\
% \midrule
MVP~\citep{chen2026mvp} & 13.96 {\scriptsize (13.10--14.82)} & 36.88 {\scriptsize (35.71--38.02)} & 68.12 {\scriptsize (67.00--69.26)} & 10.36 {\scriptsize (10.19--10.53)} \\
MVP$^{\acronym}$ & 19.16 {\scriptsize (18.22--20.15)} & 43.19 {\scriptsize (42.00--44.37)} & 72.04 {\scriptsize (70.92--73.16)} & 9.57 {\scriptsize (9.39--9.74)} \\
\midrule
FLARE~\citep{chen2026flare} & 22.66 {\scriptsize (21.63--23.74)} & 50.00 {\scriptsize (48.78--51.22)} & 75.15 {\scriptsize (74.10--76.22)} & 9.00 {\scriptsize (8.82--9.18)} \\
FLARE$^{\acronym}$ & 23.74 {\scriptsize (22.70--24.85)} & 49.82 {\scriptsize (48.57--51.11)} & 77.23 {\scriptsize (76.23--78.26)} & 8.57 {\scriptsize (8.38--8.76)} \\
\midrule
MIST \textit{No-aug.}\ & 12.16 {\scriptsize (11.35--12.99)} & 22.00 {\scriptsize (20.98--23.02)} & 40.08 {\scriptsize (38.86--41.28)} & 12.45 {\scriptsize (12.29--12.62)} \\
MIST \textit{4M-aug.}\ & 40.87 {\scriptsize (39.63--42.07)} & 59.27 {\scriptsize (58.07--60.47)} & 73.43 {\scriptsize (72.30--74.46)} & 7.18 {\scriptsize (7.00--7.37)} \\
\sourmist & 43.04 {\scriptsize (41.86--44.32)} & 64.09 {\scriptsize (62.92--65.27)} & 77.74 {\scriptsize (76.72--78.72)} & 5.83 {\scriptsize (5.65--6.00)} \\
\bottomrule
\end{tabular*}
\vspace{-3pt}
\end{table}

\textbf{\acronym-augmentation boosts encoder capabilities of candidate retrieval.} Measuring the utility of this improvement toward candidate retrieval, we observe that \sourmist achieves state-of-the-art retrieval on MassSpecGym, improving hit rates by 5-8\% over the next best model and reducing Top-1 MCES to below 6 graph edits on average
(Table~\ref{tab:encoder-audit}). We also demonstrate the spectrum-side alignment benefits other spectral encoders, improving Top-1 retrieval in all cases. While the relative improvement is most pronounced for MVP at 37\%, FLARE demonstrates less drastic benefits. Finally, as a separate control, we apply the real-neighbor tuning strategy of \citet{mismetti2025ttt} to MIST, which produces almost negligible fingerprint changes compared to \acronym (Appendix~\ref{app:real-neighbor-ttt}).

%While we did not test the fingerprint-equivalent-side alignment with these methods since they learn to fingerprint  
% someone will ask why did phase 2 not get tested. 

%The spectrum-side supervision also trains JESTR and MVP without changing their objectives or adding a fingerprint prediction head. In matched runs, MVP consensus Hit@1 rises from 15.15\% to 19.16\%. JESTR changes little at Top-1 (12.46\% to 12.52\%) and loses recall at larger ranks. 

%Appendix~\ref{app:encoder-transfer} gives matched real-only and random-augmentation controls, individual-spectrum MVP results, and implementation details. 

\vspace{-8pt}
\subsection{Improvements to the full encoder-decoder model evaluated through \textit{de novo} structure elucidation}
\label{sec:exp-denovo}
On the \textit{de novo} structural elucidation challenge, we show a combination of \acronym-based encoder and decoder pairings to fully demonstrate how our synthetic data-based approach enables complementary improvements on exact match accuracy and structural similarity.
% \vspace{-5pt}
\begin{table}[htbp]
\setlength{\abovecaptionskip}{4pt}
\caption{\textit{De novo} structure elucidation with known molecular formulae. Acc@$k$ is exact recovery (\%); Tani@$k$ is the average 2048-bit ECFP4 Tanimoto similarity. Bold and underlined entries indicate the best and second-best values. Entries marked with $\dagger$ are quoted from existing publications; the others are re-evaluated under a shared exact-match convention without tautomer canonicalization. \acronym-full further adds GLACIER-guided correction to \acronym-base. Appendix~\ref{app:denovo-runs} specifies candidate ranking, generation budgets and the reconciliation with MS-GPT's published scores.}
\label{tab:denovo-baselines}
\centering
\small
\setlength{\tabcolsep}{1pt}
\begin{tabular*}{\textwidth}{@{\extracolsep{\fill}}l*{4}{c}@{\hspace{5pt}}*{4}{c}@{}}
\toprule
& \multicolumn{4}{c}{NPLIB1} & \multicolumn{4}{c}{MassSpecGym} \\
\cmidrule(lr){2-5}\cmidrule(lr){6-9}
Model & {\fontsize{8}{10}\selectfont Acc@1} & {\fontsize{8}{10}\selectfont Tani@1} & {\fontsize{8}{10}\selectfont Acc@10} & {\fontsize{8}{10}\selectfont Tani@10} & {\fontsize{8}{10}\selectfont Acc@1} & {\fontsize{8}{10}\selectfont Tani@1} & {\fontsize{8}{10}\selectfont Acc@10} & {\fontsize{8}{10}\selectfont Tani@10} \\
\midrule
Spec2Mol$^\dagger$~\citep{litsa2023spec2mol} & 0.00 & 0.12 & 0.00 & 0.16 & 0.00 & 0.12 & 0.00 & 0.16 \\
MIST + Neuraldecipher$^\dagger$~\citep{le2020neuraldecipher} & 2.32 & 0.35 & 6.11 & 0.43 & 0.00 & 0.14 & 0.00 & 0.16 \\
MIST + MSNovelist$^\dagger$~\citep{stravs2022msnovelist} & 5.40 & 0.34 & 11.04 & 0.44 & 0.00 & 0.06 & 0.00 & 0.15 \\
MADGEN$^\dagger$~\citep{wang2025madgen} & 2.10 & 0.22 & 2.39 & 0.27 & 1.31 & 0.20 & 1.54 & 0.26 \\
MS-BART$^\dagger$~\citep{han2025msbart} & 7.45 & 0.44 & 10.99 & 0.51 & 1.26 & 0.23 & 1.28 & 0.28 \\
MSAnchor$^\dagger$~\citep{qin2026msanchor} & 8.51 & 0.38 & 16.90 & 0.49 & 2.68 & 0.32 & 4.67 & 0.41 \\
DiffMS$^\dagger$~\citep{bohde2025diffms} & 8.34 & 0.35 & 15.44 & 0.47 & 2.30 & 0.28 & 4.25 & 0.39 \\
\midrule
\multicolumn{9}{l}{\textit{Models using the} MIST  \textit{encoder, with the base 2M (NPLIB1) or 4M (MassSpecGym) augmentation}} \\
\addlinespace[2pt]
FRIGID-base~\citep{bohde2026frigid} %\textcolor{gray}{\scriptsize(w/ MIST \textit{4M/2M-aug.}\ )} 
& 12.94 & 0.50 & 18.93 & 0.56 & 8.21 & 0.37 & 9.82 & 0.42 \\
MS-GPT~\citep{zhao2026msgpt} %\textcolor{gray}{\scriptsize(w/ MIST \textit{4M/2M-aug.}\ )} 
& 16.12 & 0.52 & 26.13 & 0.60 & 8.85 & 0.38 & 11.69 & 0.44 \\
\acronym-base %\textcolor{gray}{\scriptsize(w/ MIST \textit{4M/2M-aug.}\ )} 
& 14.77 & 0.53 & 27.11 & 0.59 & 10.87 & 0.42 & 14.56 & 0.45 \\
\acronym-full %\textcolor{gray}{\scriptsize(w/ MIST \textit{4M/2M-aug.}\ )}
& 18.32 & 0.53 & 28.57 & 0.59 & 11.67 & 0.40 & 14.94 & 0.43 \\
\midrule
\multicolumn{9}{l}{\textit{Models using the} \sourmist \textit{encoder, with the full query-spectrum-aware synthetic supervision}} \\
\addlinespace[2pt]
FRIGID-base~\citep{bohde2026frigid} %\textcolor{gray}{\scriptsize(w/ \sourmist)} 
& 20.17 & 0.56 & 27.65 & 0.63 & 12.14 & 0.45 & 14.79 & 0.50 \\
FRIGID~\citep{bohde2026frigid} %\textcolor{gray}{\scriptsize(w/ \sourmist)} 
& 20.51 & 0.58 & 34.31 & \underline{0.65} & 12.82 & 0.45 & 17.48 & 0.49 \\
MS-GPT~\citep{zhao2026msgpt} %\textcolor{gray}{\scriptsize(w/ \sourmist)} 
& \underline{23.93} & \underline{0.59} & 36.02 & \textbf{0.67} & 14.29 & 0.48 & 20.07 & \underline{0.54} \\
\acronym-base %\textcolor{gray}{\scriptsize(w/ \sourmist)} 
& 23.20 & \textbf{0.61} & \underline{37.36} & \textbf{0.67} & \underline{17.09} & \textbf{0.52} & \underline{24.06} & \textbf{0.56} \\
\acronym-full %\textcolor{gray}{\scriptsize(w/ \sourmist)} 
& \textbf{27.35} & \textbf{0.61} & \textbf{40.42} & \textbf{0.67} & \textbf{17.98} & \underline{0.50} & \textbf{24.70} & \underline{0.54} \\
\bottomrule
\end{tabular*}
\vspace{-15pt}
\end{table}
\textbf{Decoder-side improvements.} First, utilizing a pre-\acronym-augmented encoder, we highlight that our scalable autoregressive decoder, \acronym-base ({-base} indicates no test-time correction),  improves upon previous state-of-the-art decoders introduced in FRIGID and MS-GPT, increasing Acc@10 to 27.11\% on NPLIB1 and 14.56\% on MassSpecGym. These values represent 43\% and 48\% relative improvements over FRIGID-base on NPLIB1 and MassSpecGym, and 4\% and 25\% relative improvements over MS-GPT, respectively. We further highlight the addition of test-time fragment-based correction to our novel decoder, denoted as \acronym-full; we observe it improves Acc@1 most noticeably, rising to 18.32 from 14.77 on NPLIB1 and to 11.67 from 10.87 on MassSpecGym. The Acc@10 and Tanimoto similarity metrics are less affected, suggesting this iterative correction helps to resolve close yet inaccurate structure proposals already ranked highly. 

\vspace{-3pt}
\textbf{Encoder-side improvements.} Second, we next focus on demonstrating the effect of \textit{encoder}-side improvements in \sourmist across multiple choices of molecular decoders, including FRIGID, MS-GPT, and our new molecular decoder (Table~\ref{tab:denovo-baselines}). Replacing MIST \textit{4M/2M-aug.}\ with \sourmist improves FRIGID-base's Top-1 exact match (Acc@1) by 56\% on NPLIB1 and 48\% on MassSpecGym. We observe similar gains for MS-GPT in terms of structural similarity and Acc@10 improvement. Coupling this work's decoder, \acronym-base, to \sourmist also improves one-shot Acc@1 to 23.20\% and 17.09\% on the two datasets. When we permit one round of test-time feedback and subsequent self-correction, \acronym-full achieves state-of-the-art exact-match accuracies among the evaluated methods: 27.35\%/40.42\% at Acc@1/Acc@10 on NPLIB1 and 17.98\%/24.70\% on MassSpecGym. Compared to previously introduced decoder choices paired with \sourmist, \acronym-full's Acc@1 gains over the strongest alternative (MS-GPT on both benchmarks) are 3.42 points on NPLIB1 and 3.69 points on MassSpecGym (14.3\% and 25.8\% relative). Altogether, these results demonstrate how multiple state-of-the-art molecular decoders improve in \textit{de novo} accuracy from the \acronym-based alignment of the spectrum-to-fingerprint encoder to the distribution of query spectra. 

\vspace{-3pt}
\textbf{Decoder perturbation and fragment-based feedback conditioning.} 
\label{sec:exp-decoder}
%\label{sec:exp-refinement}
%Molecular pretraining uses exact fingerprints, whereas the spectrum encoder supplies imperfect ones. 
We evaluate the mid-training decoder error preparation in a controlled comparison and identify it substantially improves generation of the true structure in the Top-10 candidates from 27.72\% to 37.36\% on NPLIB1 and from 18.44\% to 24.06\% on MassSpecGym (35\% and 30\% relative improvements; Table~\ref{tab:perturbation-ablation}). %  with fixed input fingerprints and a 50-beam budget, 5000 mid-training updates on perturbed fingerprints raise Acc@10 from 27.47\% to 36.14\% and Acc@1 from 22.22\% to 23.81\%.
With the final \sourmist encoders, one feedback-aware correction round raises Acc@1/10 from 23.20\%/37.36\% to 27.35\%/40.42\% on NPLIB1 and from 17.09\%/24.06\% to 17.98\%/24.70\% on MassSpecGym. A second round does not provide meaningful improvement (Appendix~\ref{app:decoder-ablation}), indicating sharply diminishing returns from this approach to self-correction. %Forward simulation thus helps recover structures absent from the initial pool, with diminishing returns from further correction. 
% \textit{[A performance--FLOPs comparison will separate encoder and decoder training costs from per-query retrieval, simulation, and correction costs.]}

\begin{wrapfigure}[18]{r}{0.75\textwidth}
\centering
\vspace{-15pt}
\includegraphics[width=0.75\textwidth]{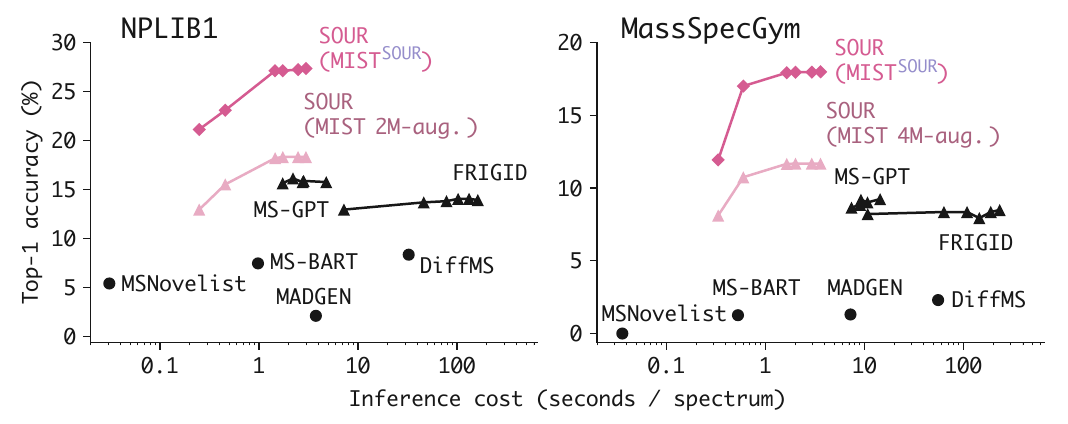}
\vspace{-20pt}
\caption{Top-1 structure recovery versus inference cost on NPLIB1 and MassSpecGym. Curves vary the test-time generation and correction budgets. The two \acronym decoder curves use MIST \textit{4M/2M-aug.}\ ($\blacktriangle$) and \sourmist ($\blacklozenge$) as their encoders. The first two points of each \acronym curve represent \acronym-base performance; subsequent points represent \acronym-full performance. MS-GPT and FRIGID use MIST \textit{4M/2M-aug.}\ in their encoders ($\blacktriangle$). All other decoders represented use their originally packaged encoders (\(\bullet\)).}
\label{fig:inference-cost}
\end{wrapfigure}
\vspace{-3pt}
\textbf{Computational cost.} %\acronym-decoder also achieves strong inference-time efficiency. 
As shown in Figure~\ref{fig:inference-cost}, \acronym establishes a new Pareto front (toward top left) in the performance--cost trade-off while scaling more efficiently than prior models. In comparing \acronym-full with other \textit{de novo} elucidators, we break down the compute costs of steps (synthetic data generation, training, and inference-based correction) in Table~\ref{tab:training-compute}. We observe that even when \sourmist adds more test-time synthetic-data generation and training cost compared to previous models, by amortizing to a per-test-sample basis, it still achieves similar overall inference cost, outperforming diffusion-based models like FRIGID and DiffMS.

%\vspace{-12pt}
\section{Discussion and Conclusion}
%\vspace{-8pt}
\label{sec:conclusion}

\acronym establishes a novel, query-conditioned synthetic scaling strategy to guide the usage of relevant synthetic data as demonstrated in the context of MS/MS-based structure elucidation. % accuracy frontier for MS/MS-based structure elucidation as a representative scientific inverse problem. 
Our query-conditioned augmentation strategy improves spectral encoding across multiple encoder architectures, and, when coupled with existing fingerprint-to-structure decoders, improves \emph{de novo} elucidation accuracy. %readily improving auxiliary molecular decoding strategies that rely on these otherwise data-constrained encoders. 
We further introduce a scalable autoregressive decoder that learns to adapt to imperfect predicted fingerprints and iteratively refine candidates through forward-model feedback. We demonstrate improvements to state-of-the-art elucidation accuracy for both retrieval and \emph{de novo} settings at reduced inference cost. 
%  By using observed spectra to select and progressively construct spectral-/fingerprint-side synthetic supervisions, the resulting encoder improvements benefit several molecular decoders, while the scalable autoregressive decoder also learns to adapt to imperfect predicted fingerprints and iteratively refine candidate leveraging simulated fragment feedback. 
%on the formula-conditioned MassSpecGym and NPLIB1 benchmarks.
%%% astra-generated, use carefully!!
%Query-conditioned augmentation improves spectral encoding across multiple architectures, and the resulting fingerprints benefit several molecular decoders. 
%Training an autoregressive decoder to accommodate fingerprint errors and use simulated fragment feedback further improves exact structure recovery on the formula-conditioned MassSpecGym and NPLIB1 benchmarks.
% Our results highlight promising gains on retrieval and \textit{de novo} evaluation while maintaining tractable inference-time compute costs. 
We acknowledge that these data augmentation approaches benefit from the use of unlabeled structures similar to test structures; we emphasize, however, that test structures are fully excluded and that the information used for prediction is realistic information to have accessible at inference time in \textit{de novo} elucidation settings, i.e., the unlabeled query spectra only. 
Looking forward, we anticipate methods to build upon \acronym by further considering simulator uncertainty and to source libraries of hypothetical structures from generative models rather than a fixed library such as PubChem. We expect \acronym to readily apply to other scientific inverse problems where forward models are performant, %where scarce experimental labels are a limiting factor
such as generative protein design (inverse of protein folding) and property-conditioned molecular design (inverse of molecular property prediction). 
% particularly when extending the method to other inverse problems with 

%Retrieval and simulation quality remain limiting factors. Incorrect neighbors can steer adaptation toward the wrong chemistry, while missing or inaccurate fragments can misdirect correction. The uneven transfer across encoders and the small benefit of a second correction round limit the gains from additional computation. Further progress will require better retrieval or feedback that accounts for simulator uncertainty, particularly when extending the method to other inverse problems with scarce experimental labels.

\subsection*{AI use statement}
AI-assisted tools were used for language editing, implementation review, and evaluation scripting.

\subsection*{Reproducibility statement}
Appendix~\ref{app:selection} describes the data and evaluation protocols. Appendices~\ref{app:encoder} and \ref{app:midtrain} specify encoder and decoder training. Appendix~\ref{app:decoder-ablation} reports supplementary results and computational costs. The entire codebase can be found at \url{https:
//github.com/coleygroup/SOUR}.

\bibliography{iclr2027_conference}

@article{kalia2025jestr,
  title = {{JESTR}: Joint Embedding Space Technique for Ranking Candidate Molecules for the Annotation of Untargeted Metabolomics Data},
  author = {Apurva Kalia and Yan Zhou Chen and Dilip Krishnan and Soha Hassoun},
  journal = {Bioinformatics},
  volume = {41},
  number = {7},
  pages = {btaf354},
  year = {2025},
  doi = {10.1093/bioinformatics/btaf354},
  url = {https://doi.org/10.1093/bioinformatics/btaf354},
}

@article{goldman2023mist,
  title = {{Annotating metabolite mass spectra with domain-inspired chemical formula transformers}},
  author = {Samuel Goldman and Jeremy Wohlwend and Martin Stra{\v{z}}ar and Guy Haroush and Ramnik J. Xavier and Connor W. Coley},
  year = {2023},
  journal = {Nature Machine Intelligence},
  doi = {10.1038/s42256-023-00708-3},
  url = {https://doi.org/10.1038/s42256-023-00708-3},
  volume = {5},
  pages = {965--979},
  number = {9},
}

@article{litsa2023spec2mol,
  title = {{An end-to-end deep learning framework for translating mass spectra to de-novo molecules}},
  author = {Eleni E. Litsa and Vijil Chenthamarakshan and Payel Das and Lydia E. Kavraki},
  year = {2023},
  journal = {Communications Chemistry},
  doi = {10.1038/s42004-023-00932-3},
  url = {https://doi.org/10.1038/s42004-023-00932-3},
  volume = {6},
  pages = {132},
  number = {1},
}

@article{le2020neuraldecipher,
  title = {{Neuraldecipher -- reverse-engineering extended-connectivity fingerprints (ECFPs) to their molecular structures}},
  author = {Tuan Le and Robin Winter and Frank No{\'{e}} and Djork-Arn{\'{e}} Clevert},
  year = {2020},
  journal = {Chemical Science},
  doi = {10.1039/d0sc03115a},
  url = {https://doi.org/10.1039/d0sc03115a},
  volume = {11},
  pages = {10378--10389},
  number = {38},
}

@article{goldman2024iceberg,
  title = {{Generating Molecular Fragmentation Graphs with Autoregressive Neural Networks}},
  author = {Samuel Goldman and Janet Li and Connor W. Coley},
  year = {2024},
  journal = {Analytical Chemistry},
  doi = {10.1021/acs.analchem.3c04654},
  url = {https://doi.org/10.1021/acs.analchem.3c04654},
  volume = {96},
  pages = {3419--3428},
  number = {8},
}

@article{rogers2010ecfp,
  title = {{Extended-Connectivity Fingerprints}},
  author = {David Rogers and Mathew Hahn},
  year = {2010},
  journal = {Journal of Chemical Information and Modeling},
  doi = {10.1021/ci100050t},
  url = {https://doi.org/10.1021/ci100050t},
  volume = {50},
  pages = {742--754},
  number = {5},
}

@article{duhrkop2015csi,
  title = {{Searching molecular structure databases with tandem mass spectra using CSI:FingerID}},
  author = {Kai D{\"{u}}hrkop and Huibin Shen and Marvin Meusel and Juho Rousu and Sebastian B{\"{o}}cker},
  year = {2015},
  journal = {Proceedings of the National Academy of Sciences},
  doi = {10.1073/pnas.1509788112},
  url = {https://doi.org/10.1073/pnas.1509788112},
  volume = {112},
  pages = {12580--12585},
  number = {41},
}

@article{noutahi2024safe,
  title = {{Gotta be {SAFE}: A New Framework for Molecular Design}},
  author = {Emmanuel Noutahi and Cristian Gabellini and Michael Craig and Jonathan S. C. Lim and Prudencio Tossou},
  year = {2024},
  journal = {Digital Discovery},
  doi = {10.1039/D4DD00019F},
  url = {https://doi.org/10.1039/D4DD00019F},
  volume = {3},
  pages = {796--804},
}

@article{stravs2022msnovelist,
  title = {{{MSNovelist}: De Novo Structure Generation from Mass Spectra}},
  author = {Michael A. Stravs and Kai D{\"{u}}hrkop and Sebastian B{\"{o}}cker and Nicola Zamboni},
  year = {2022},
  journal = {Nature Methods},
  doi = {10.1038/s41592-022-01486-3},
  url = {https://doi.org/10.1038/s41592-022-01486-3},
  volume = {19},
  pages = {865--870},
}

@inproceedings{han2025msbart,
  title = {{MS-BART}: Unified Modeling of Mass Spectra and Molecules for Structure Elucidation},
  author = {Yang Han and Pengyu Wang and Kai Yu and Xin Chen and Lu Chen},
  booktitle = {Advances in Neural Information Processing Systems},
  year = {2025},
  volume = {38},
  url = {https://papers.neurips.cc/paper_files/paper/2025/hash/a1b71d48d4806ecbe5a9e19fa3f10fdc-Abstract-Conference.html},
}

@article{qin2026msanchor,
  title = {{MSAnchor}: De Novo Molecular Generation from Mass Spectrometry Data with Anchor-Extended Molecular Scaffolds},
  author = {Qin, Xiaohan and Wang, Chao and Zhou, Zhengyang and Chen, Linjiang and Du, Wenjie and Wang, Yang},
  journal = {Proceedings of the AAAI Conference on Artificial Intelligence},
  volume = {40},
  number = {2},
  pages = {953--961},
  year = {2026},
  doi = {10.1609/aaai.v40i2.37064}
}

@inproceedings{bohde2025diffms,
  title = {{{DiffMS}: Diffusion Generation of Molecules Conditioned on Mass Spectra}},
  author = {Montgomery Bohde and Mrunali Manjrekar and Runzhong Wang and Shuiwang Ji and Connor W. Coley},
  year = {2025},
  booktitle = {Proceedings of the International Conference on Machine Learning},
  url = {https://proceedings.mlr.press/v267/bohde25a.html},
  series = {Proceedings of Machine Learning Research},
  volume = {267},
  pages = {4737--4756},
}

@inproceedings{wang2025madgen,
  title = {{{MADGEN}: Mass-Spec Attends to De Novo Molecular Generation}},
  author = {Yinkai Wang and Xiaohui Chen and Liping Liu and Soha Hassoun},
  year = {2025},
  booktitle = {International Conference on Learning Representations},
  url = {https://proceedings.iclr.cc/paper_files/paper/2025/hash/369b98cf81d9ee544f64f1784049e44f-Abstract-Conference.html},
}

@article{neo2025molforge,
  title = {{One Small Step with Fingerprints, One Giant Leap for De Novo Molecule Generation from Mass Spectra}},
  author = {Neo, Neng Kai Nigel and Lim, Jing and Ngoui, Yong Zhau Preston and Koh, Xue Ting Serene and Shen, Bingquan},
  year = {2025},
  journal = {arXiv preprint arXiv:2508.04180},
  url = {https://arxiv.org/abs/2508.04180},
}

@article{bohde2026frigid,
  title = {{Scaling Diffusion-Based Molecular Generation from Mass Spectra at Training and Inference Time}},
  author = {Montgomery Bohde and Hongxuan Liu and Mrunali Manjrekar and Magdalena Lederbauer and Shuiwang Ji and Runzhong Wang and Connor W. Coley},
  year = {2026},
  journal = {arXiv preprint arXiv:2604.16648},
  url = {https://arxiv.org/abs/2604.16648},
}

@article{zhao2026msgpt,
  title = {{Rethinking {MS/MS} De Novo Structure Elucidation as Spectrum-Induced Posterior Querying of a Molecule-Language Model}},
  author = {Xin Zhao and Yumin Liu and Zhuo Li and Weichu Zheng and Feng Zhu and Xiaokang Yang and Yaohui Jin and Yanyan Xu},
  year = {2026},
  journal = {arXiv preprint arXiv:2607.23607},
  url = {https://arxiv.org/abs/2607.23607},
}

@article{wang2026glacier,
  title = {{Rethinking Mass Spectrum Prediction as an Object Detection Problem}},
  author = {Rui-Xi Wang and Runzhong Wang and Connor W. Coley},
  year = {2026},
  journal = {arXiv preprint arXiv:2606.29161},
  url = {https://arxiv.org/abs/2606.29161},
}

@article{mismetti2025ttt,
  title = {{Test-Time Tuned Language Models Enable End-to-end De Novo Molecular Structure Generation from {MS/MS} Spectra}},
  author = {Laura Mismetti and Marvin Alberts and Andreas Krause and Mara Graziani},
  year = {2025},
  journal = {arXiv preprint arXiv:2510.23746},
  url = {https://arxiv.org/abs/2510.23746},
}

@article{manjrekar2026foam,
  title = {{Generative Structural Elucidation from Mass Spectra as an Iterative Optimization Problem}},
  author = {Mrunali Manjrekar and Runzhong Wang and Samuel Goldman and Jenna C. Fromer and Connor W. Coley},
  year = {2026},
  journal = {arXiv preprint arXiv:2602.07709},
  url = {https://arxiv.org/abs/2602.07709},
}

@article{wang2025neural,
  title = {{Neural Spectral Prediction for Structure Elucidation with Tandem Mass Spectrometry}},
  author = {Runzhong Wang and Mrunali Manjrekar and Babak Mahjour and Julian Avila-Pacheco and Joules Provenzano and Erin Reynolds and Magdalena Lederbauer and Eivgeni Mashin and Samuel Goldman and Mingxun Wang and Jing-Ke Weng and Desir{\'{e}}e L. Plata and Clary B. Clish and Connor W. Coley},
  year = {2025},
  journal = {bioRxiv},
  doi = {10.1101/2025.05.28.656653},
  url = {https://doi.org/10.1101/2025.05.28.656653},
}

@article{young2024massformer,
  title = {Tandem mass spectrum prediction for small molecules using graph transformers},
  author = {Adamo Young and Hannes R{\"{o}}st and Bo Wang},
  journal = {Nature Machine Intelligence},
  year = {2024},
  volume = {6},
  pages = {404--416},
  doi = {10.1038/s42256-024-00816-8},
  url = {https://doi.org/10.1038/s42256-024-00816-8},
}

@inproceedings{murphy2023graffms,
  title = {Efficiently predicting high resolution mass spectra with graph neural networks},
  author = {Michael Murphy and Stefanie Jegelka and Ernest Fraenkel and Tobias Kind and David Healey and Thomas Butler},
  booktitle = {Proceedings of the 40th International Conference on Machine Learning},
  series = {Proceedings of Machine Learning Research},
  year = {2023},
  volume = {202},
  pages = {25549--25562},
  url = {https://proceedings.mlr.press/v202/murphy23a.html},
}

@article{young2025fragnnet,
  title = {{FraGNNet}: A Deep Probabilistic Model for Mass Spectrum Prediction},
  author = {Adamo Young and Fei Wang and David S. Wishart and Bo Wang and Hannes R{\"{o}}st and Russell Greiner},
  journal = {Transactions on Machine Learning Research},
  year = {2025},
  url = {https://openreview.net/forum?id=UsqeHx9Mbx},
}

@inproceedings{bushuiev2024massspecgym,
  title = {{{MassSpecGym}: A Benchmark for the Discovery and Identification of Molecules}},
  author = {Roman Bushuiev and Anton Bushuiev and Niek F. de Jonge and Adamo Young and Fleming Kretschmer and Raman Samusevich and Janne Heirman and Fei Wang and Luke Zhang and Kai D{\"{u}}hrkop and Marcus Ludwig and Nils A. Haupt and Apurva Kalia and Corinna Brungs and Robin Schmid and Russell Greiner and Bo Wang and David S. Wishart and Li-Ping Liu and Juho Rousu and Wout Bittremieux and Hannes R{\"{o}}st and Tytus D. Mak and Soha Hassoun and Florian Huber and Justin J. J. van der Hooft and Michael A. Stravs and Sebastian B{\"{o}}cker and Josef Sivic and Tom{\'{a}}{\v{s}} Pluskal},
  year = {2024},
  booktitle = {Advances in Neural Information Processing Systems},
  url = {https://arxiv.org/abs/2410.23326},
  volume = {37},
  note = {Datasets and Benchmarks Track},
}

@article{bushuiev2026dreams,
  title = {{Self-supervised learning of molecular representations from millions of tandem mass spectra using {DreaMS}}},
  author = {Roman Bushuiev and Anton Bushuiev and Raman Samusevich and Corinna Brungs and Josef Sivic and Tom{\'{a}}{\v{s}} Pluskal},
  year = {2026},
  journal = {Nature Biotechnology},
  volume = {44},
  pages = {630--640},
  doi = {10.1038/s41587-025-02663-3},
  url = {https://doi.org/10.1038/s41587-025-02663-3},
}

@article{liu2026massspecgymwild,
  title = {{MassSpecGym in the Wild: Uncovering and Correcting Evaluation Pitfalls in AI-Driven Molecule Discovery}},
  author = {Hongxuan Liu and Roman Bushuiev and Ivy Lightheart and Mrunali Manjrekar and Anton Bushuiev and Magdalena Lederbauer and Filip Jozefov and Yinkai Wang and Soha Hassoun and Josef Sivic and James Taylor and Runzhong Wang and David Healey and Tom{\'{a}}{\v{s}} Pluskal and Connor W. Coley},
  journal = {arXiv preprint arXiv:2606.19624},
  year = {2026},
  url = {https://arxiv.org/abs/2606.19624},
}

@article{dou2023smalldata,
  title = {Machine Learning Methods for Small Data Challenges in Molecular Science},
  author = {Bozheng Dou and Zailiang Zhu and Ekaterina Merkurjev and Lu Ke and Long Chen and Jian Jiang and Yueying Zhu and Jie Liu and Bengong Zhang and Guo-Wei Wei},
  journal = {Chemical Reviews},
  year = {2023},
  volume = {123},
  number = {13},
  pages = {8736--8780},
  doi = {10.1021/acs.chemrev.3c00189},
  url = {https://doi.org/10.1021/acs.chemrev.3c00189},
}

@article{vanbreugel2024synthetic,
  title = {Synthetic data in biomedicine via generative artificial intelligence},
  author = {Boris {van Breugel} and Tennison Liu and Dino Oglic and Mihaela {van der Schaar}},
  journal = {Nature Reviews Bioengineering},
  year = {2024},
  volume = {2},
  pages = {991--1004},
  doi = {10.1038/s44222-024-00245-7},
  url = {https://www.nature.com/articles/s44222-024-00245-7},
}

@inproceedings{sun2020ttt,
  title = {{Test-Time Training with Self-Supervision for Generalization under Distribution Shifts}},
  author = {Yu Sun and Xiaolong Wang and Zhuang Liu and John Miller and Alexei A. Efros and Moritz Hardt},
  year = {2020},
  booktitle = {Proceedings of the International Conference on Machine Learning},
  url = {https://proceedings.mlr.press/v119/sun20b.html},
  series = {Proceedings of Machine Learning Research},
  volume = {119},
  pages = {9229--9248},
}

@inproceedings{hubotter2025sift,
  title = {{Efficiently Learning at Test-Time: Active Fine-Tuning of {LLMs}}},
  author = {Jonas H{\"{u}}botter and Sascha Bongni and Ido Hakimi and Andreas Krause},
  year = {2025},
  booktitle = {International Conference on Learning Representations},
  url = {https://proceedings.iclr.cc/paper_files/paper/2025/hash/ba942323c447c9bbb9d4b638eadefab9-Abstract-Conference.html},
}

@inproceedings{snell2025testtime,
  title = {Scaling {LLM} Test-Time Compute Optimally Can be More Effective than Scaling Parameters for Reasoning},
  author = {Charlie Snell and Jaehoon Lee and Kelvin Xu and Aviral Kumar},
  booktitle = {International Conference on Learning Representations},
  year = {2025},
  url = {https://proceedings.iclr.cc/paper_files/paper/2025/hash/1b623663fd9b874366f3ce019fdfdd44-Abstract-Conference.html},
}

@inproceedings{madaan2023selfrefine,
  title = {{{Self-Refine}: Iterative Refinement with Self-Feedback}},
  author = {Aman Madaan and Niket Tandon and Prakhar Gupta and Skyler Hallinan and Luyu Gao and Sarah Wiegreffe and Uri Alon and Nouha Dziri and Shrimai Prabhumoye and Yiming Yang and Shashank Gupta and Bodhisattwa Prasad Majumder and Katherine Hermann and Sean Welleck and Amir Yazdanbakhsh and Peter Clark},
  year = {2023},
  booktitle = {Advances in Neural Information Processing Systems},
  url = {https://arxiv.org/abs/2303.17651},
  volume = {36},
}

@inproceedings{kumar2025score,
  title = {{Training Language Models to Self-Correct via Reinforcement Learning}},
  author = {Aviral Kumar and Vincent Zhuang and Rishabh Agarwal and Yi Su and John D. Co-Reyes and Avi Singh and Kate Baumli and Shariq Iqbal and Colton Bishop and Rebecca Roelofs and Lei M. Zhang and Kay McKinney and Disha Shrivastava and Cosmin Paduraru and George Tucker and Doina Precup and Feryal Behbahani and Aleksandra Faust},
  year = {2025},
  booktitle = {International Conference on Learning Representations},
  url = {https://arxiv.org/abs/2409.12917},
}

@article{gunasekar2023textbooks,
  title = {Textbooks Are All You Need},
  author = {Suriya Gunasekar and Yi Zhang and Jyoti Aneja and Caio C{\'{e}}sar Teodoro Mendes and Allie {Del Giorno} and Sivakanth Gopi and Mojan Javaheripi and Piero Kauffmann and Gustavo {de Rosa} and Olli Saarikivi and Adil Salim and Shital Shah and Harkirat Singh Behl and Xin Wang and S{\'{e}}bastien Bubeck and Ronen Eldan and Adam Tauman Kalai and Yin Tat Lee and Yuanzhi Li},
  journal = {arXiv preprint arXiv:2306.11644},
  year = {2023},
  url = {https://arxiv.org/abs/2306.11644},
}

@inproceedings{wang2023selfinstruct,
  title = {{Self-Instruct}: Aligning Language Models with Self-Generated Instructions},
  author = {Yizhong Wang and Yeganeh Kordi and Swaroop Mishra and Alisa Liu and Noah A. Smith and Daniel Khashabi and Hannaneh Hajishirzi},
  booktitle = {Proceedings of the 61st Annual Meeting of the Association for Computational Linguistics (Volume 1: Long Papers)},
  year = {2023},
  pages = {13484--13508},
  doi = {10.18653/v1/2023.acl-long.754},
  url = {https://aclanthology.org/2023.acl-long.754/},
}

@inproceedings{kang2025synthetic,
  title = {Demystifying Synthetic Data in {LLM} Pre-training: A Systematic Study of Scaling Laws, Benefits, and Pitfalls},
  author = {Feiyang Kang and Newsha Ardalani and Michael Kuchnik and Youssef Emad and Mostafa Elhoushi and Shubhabrata Sengupta and Shang-Wen Li and Ramya Raghavendra and Ruoxi Jia and Carole-Jean Wu},
  booktitle = {Proceedings of the 2025 Conference on Empirical Methods in Natural Language Processing},
  year = {2025},
  pages = {10739--10758},
  doi = {10.18653/v1/2025.emnlp-main.544},
  url = {https://aclanthology.org/2025.emnlp-main.544/},
}

@inproceedings{gerstgrasser2024collapse,
  title = {Is Model Collapse Inevitable? Breaking the Curse of Recursion by Accumulating Real and Synthetic Data},
  author = {Matthias Gerstgrasser and Rylan Schaeffer and Apratim Dey and Rafael Rafailov and Henry Sleight and John Hughes and Tomasz Korbak and Rajashree Agrawal and Dhruv Pai and Andrey Gromov and Daniel A. Roberts and Diyi Yang and David L. Donoho and Sanmi Koyejo},
  booktitle = {Conference on Language Modeling},
  year = {2024},
  url = {https://openreview.net/forum?id=5B2K4LRgmz},
}

@inproceedings{shi2025collapse,
  title = {A Closer Look at Model Collapse: From a Generalization-to-Memorization Perspective},
  author = {Lianghe Shi and Meng Wu and Huijie Zhang and Zekai Zhang and Molei Tao and Qing Qu},
  booktitle = {Advances in Neural Information Processing Systems},
  volume = {38},
  year = {2025},
  url = {https://proceedings.neurips.cc/paper_files/paper/2025/hash/39d3b980155d3d52613e412b018004a4-Abstract-Conference.html},
}

@ARTICLE{Sennrich2015-pj,
  title         = "Improving neural Machine Translation models with monolingual
                   data",
  author        = "Sennrich, Rico and Haddow, Barry and Birch, Alexandra",
  journal       = "arXiv [cs.CL]",
  month         =  nov,
  year          =  2015,
  archivePrefix = "arXiv",
  primaryClass  = "cs.CL"
}

@ARTICLE{Wang2025-jn,
  title         = "Neural graph matching improves retrieval augmented generation
                   in molecular machine learning",
  author        = "Wang, Runzhong and Wang, Rui-Xi and Manjrekar, Mrunali and
                   Coley, Connor W",
  journal       = "arXiv [cs.LG]",
  month         =  feb,
  year          =  2025,
  archivePrefix = "arXiv",
  primaryClass  = "cs.LG"
}

@ARTICLE{van-der-Hooft2016-gf,
  title     = "Topic modeling for untargeted substructure exploration in
               metabolomics",
  author    = "van der Hooft, Justin Johan Jozias and Wandy, Joe and Barrett,
               Michael P and Burgess, Karl E V and Rogers, Simon",
  journal   = "Proc. Natl. Acad. Sci. U. S. A.",
  publisher = "Proceedings of the National Academy of Sciences",
  volume    =  113,
  number    =  48,
  pages     = "13738--13743",
  month     =  nov,
  year      =  2016,
  language  = "en"
}

@ARTICLE{Shahneh2024-jh,
  title     = "{ModiFinder}: Tandem mass spectral alignment enables structural
               modification site localization",
  author    = "Shahneh, Mohammad Reza Zare and Strobel, Michael and Vitale,
               Giovanni Andrea and Geibel, Christian and Abiead, Yasin El and
               Garg, Neha and Wagner, Berenike and Forchhammer, Karl and Aron,
               Allegra and Phelan, Vanessa V and Petras, Daniel and Wang,
               Mingxun",
  journal   = "J. Am. Soc. Mass Spectrom.",
  publisher = "American Chemical Society (ACS)",
  volume    =  35,
  number    =  11,
  pages     = "2564--2578",
  month     =  nov,
  year      =  2024,
  language  = "en"
}

@ARTICLE{Alberts2024-kr,
  title         = "Unraveling molecular structure: A multimodal spectroscopic
                   dataset for chemistry",
  author        = "Alberts, Marvin and Schilter, Oliver and Zipoli, Federico and
                   Hartrampf, Nina and Laino, Teodoro",
  journal       = "arXiv [physics.chem-ph]",
  month         =  jul,
  year          =  2024,
  archivePrefix = "arXiv",
  primaryClass  = "physics.chem-ph"
}

@ARTICLE{Unberath2018-cy,
  title         = "{DeepDRR} -- A catalyst for machine learning in
                   fluoroscopy-guided procedures",
  author        = "Unberath, Mathias and Zaech, Jan-Nico and Lee, Sing Chun and
                   Bier, Bastian and Fotouhi, Javad and Armand, Mehran and
                   Navab, Nassir",
  journal       = "arXiv [physics.med-ph]",
  month         =  mar,
  year          =  2018,
  archivePrefix = "arXiv",
  primaryClass  = "physics.med-ph"
}

@ARTICLE{Hardt2023-vd,
  title         = "Test-time training on nearest neighbors for large language
                   models",
  author        = "Hardt, Moritz and Sun, Yu",
  journal       = "arXiv [cs.CL]",
  month         =  may,
  year          =  2023,
  archivePrefix = "arXiv",
  primaryClass  = "cs.CL"
}

@inproceedings{hsu2022inversefolding,
  title = {Learning inverse folding from millions of predicted structures},
  author = {Chloe Hsu and Robert Verkuil and Jason Liu and Zeming Lin and Brian Hie and Tom Sercu and Adam Lerer and Alexander Rives},
  booktitle = {Proceedings of the 39th International Conference on Machine Learning},
  series = {Proceedings of Machine Learning Research},
  volume = {162},
  pages = {8946--8970},
  year = {2022},
  url = {https://proceedings.mlr.press/v162/hsu22a.html},
}

@inproceedings{daras2025ambient,
  title = {{Ambient Proteins}: Training Diffusion Models on Noisy Structures},
  author = {Giannis Daras and Jeffrey Ouyang-Zhang and Krithika Ravishankar and Constantinos Daskalakis and Adam Klivans and Daniel Diaz},
  booktitle = {Advances in Neural Information Processing Systems},
  volume = {38},
  year = {2025},
  doi = {10.52202/085713-2197},
  url = {https://proceedings.neurips.cc/paper_files/paper/2025/hash/5e9a29833416e5be3ef3a920489e3375-Abstract-Conference.html},
}

@article{chen2026mvp,
  title = {Learning from All Views: A Multiview Contrastive Framework for Metabolite Annotation},
  author = {Yan Zhou Chen and Soha Hassoun},
  journal = {Analytical Chemistry},
  volume = {98},
  number = {9},
  pages = {6598--6606},
  year = {2026},
  doi = {10.1021/acs.analchem.5c05675},
  url = {https://pubs.acs.org/doi/10.1021/acs.analchem.5c05675},
}

@article{chen2026flare,
  title = {{FLARE}: Fine-grained Learning for Alignment of spectra-molecule {REpresentation} Enhances Metabolite Annotation},
  author = {Yan Zhou Chen and Blake Rushing and Soha Hassoun},
  journal = {bioRxiv},
  year = {2026},
  doi = {10.64898/2026.01.27.702086},
  url = {https://www.biorxiv.org/content/10.64898/2026.01.27.702086v1},
}

@article{kim2025pubchem,
title = {{PubChem} 2025 update},
author = {Kim, Sunghwan and Chen, Jie and Cheng, Tiejun and Gindulyte, Asta and He, Jia and He, Siqian and Li, Qingliang and Shoemaker, Benjamin A. and Thiessen, Paul A. and Yu, Bo and Zaslavsky, Leonid and Zhang, Jian and Bolton, Evan E.},
journal = {Nucleic Acids Research},
volume = {53},
number = {D1},
pages = {D1516--D1525},
year = {2025},
doi = {10.1093/nar/gkae1059},
url = {https://doi.org/10.1093/nar/gkae1059}
}

@inproceedings{cormack2009reciprocal,
  author    = {Cormack, Gordon V. and Clarke, Charles L. A. and Buettcher, Stefan},
  title     = {Reciprocal Rank Fusion Outperforms {Condorcet} and Individual Rank Learning Methods},
  booktitle = {Proceedings of the 32nd International ACM SIGIR Conference on Research and Development in Information Retrieval},
  pages     = {758--759},
  year      = {2009},
  doi       = {10.1145/1571941.1572114},
  url       = {https://doi.org/10.1145/1571941.1572114}
}
\bibliographystyle{iclr2027_conference}

\clearpage
\appendix
\section{Data and evaluation}
\label{app:selection}

\subsection{Benchmarks and metrics}

We use the supplied molecular formula and the official splits of MassSpecGym and NPLIB1. MassSpecGym contains 194,119 training, 19,429 validation, and 17,556 test spectra; NPLIB1 contains 9,181, 401, and 819, respectively. Results are averaged over spectra, so molecules with repeated measurements retain their benchmark weighting. Our \textit{de novo} evaluations keep the full test denominator and count unavailable predictions as failures.

Encoder Tanimoto compares the thresholded binary fingerprint prediction with the target fingerprint using 4096-bit radius-2 Morgan fingerprints ($d=4096$ in Section~\ref{sec:ttt}). For formula-based retrieval, Hit rate@$k$ measures exact connectivity recovery within the top $k$ candidates, and MCES@1 is the maximum common edge subgraph distance to the top-ranked candidate. For \textit{de novo} generation, Acc@$k$ measures exact recovery within the top $k$ candidates and Tani@$k$ reports the maximum 2048-bit radius-2 Morgan (ECFP4) Tanimoto similarity among the top $k$ candidates, averaged over queries following standard benchmark conventions~\citep{bushuiev2024massspecgym,bohde2025diffms}. Exact recovery in all evaluations is defined by planar molecular connectivity via the first 14 InChIKey characters, without requiring stereochemical recovery. Empty candidate lists receive zero accuracy and similarity.

Retrieval confidence intervals follow the MassSpecGym 99.9\% BCa bootstrap protocol: 20,000 resamples and seed 20260505. Each resampled unit is a test spectrum. These intervals describe test-spectrum variability for a fixed model; they do not capture variation across training runs or account for dependence between measurements of the same molecule. MCES uses threshold 15, the stronger bound, and a 600-second solver limit. The threshold is an algorithm setting, not a cap on reported distances.

\subsection{Molecular collections and synthetic spectra}
\label{app:sources}

We distinguish query-independent augmentation, which samples molecules without consulting test spectra, from the two synthetic sources used by \acronym: fingerprint neighbors of labeled training molecules ($\mathcal D_{\text{nbr}}$) and candidates retrieved for the observed queries ($\mathcal D_{\text{qry, spec}}(\mathcal Q)$). The query-independent baselines use the official refined four-million-molecule MassSpecGym collection and two million PubChem molecules for NPLIB1. Consistent with Section~\ref{sec:experiments}, we denote these encoders by MIST \textit{4M-aug.}\ and MIST \textit{2M-aug.}, or MIST \textit{4M/2M-aug.}\ jointly. These counts refer to distinct source molecules prior to multi-condition simulation and multi-epoch training.

Query-conditioned retrieval searches the PubChem library $\mathcal P$ of approximately 104 million structures after removing all MassSpecGym and NPLIB1 validation and test structures (matched by 14-character InChIKey connectivity) in advance, guaranteeing that every synthetic corpus is free of held-out exact matches. Candidates are filtered within a neutral precursor mass window $\delta$ of $\pm0.01$~Da for MassSpecGym and $\pm0.1$~Da for NPLIB1, then ranked by spectral cosine similarity $s_{\text{spec}}$ on max-normalized, 0.1-Da binned spectra (with precursor peaks removed) under the query's adduct $a_i$ and instrument $u_i$ (Eq.~\ref{eq:query}). For Phase~1, we retain up to $K_{\text{qry}}=64$ candidates per MassSpecGym query and $K_{\text{qry}}=2048$ per NPLIB1 query in $\mathcal R(y_i)$ and simulate each across collision energies $\Omega_i=\{10, 20, 30, 40, 50\}$~eV (Eq.~\ref{eq:query-synthesis}). The narrower mass window and smaller per-query cap on MassSpecGym versus the wider window and larger cap on NPLIB1 are chosen to compensate for the $>21\times$ difference in query-set size ($n=17{,}556$ vs.\ $n=819$) and sparser high-mass natural-product coverage in PubChem, bringing $\mathcal D_{\text{qry, spec}}(\mathcal Q)$ to a comparable multi-million scale on both benchmarks without incurring prohibitive simulation cost on MassSpecGym; validation checks confirm that encoder performance is insensitive to moderate changes in $\delta$ and $K_{\text{qry}}$ once pool coverage reaches this regime. Deduplicating shared molecule--adduct--instrument--energy tuples across queries and excluding simulator-incompatible structures yields the exact realized counts of 2,538,635 synthetic spectra (462,115 molecules) for MassSpecGym and 7,654,065 synthetic spectra (1,457,761 molecules) for NPLIB1. For Phase~2, constructing one medoid pseudo-label per supported query spectrum produces $\mathcal D_{\text{qry, fp}}(\mathcal Q)$ with 17,556 pairs for MassSpecGym and 803 pairs for NPLIB1 (16 of the 819 NPLIB1 queries have no simulator-compatible candidate within $\pm0.1$~Da during pseudo-label construction, though all 819 queries remain in test evaluation).

Training-neighbor augmentation ($\mathcal D_{\text{nbr}}$, Eq.~\ref{eq:train-neighbors}) retrieves PubChem structures by Tanimoto similarity $T(z(x),z_j)$ to labeled training molecules. Because the two training splits differ substantially in size (194,119 vs.\ 9,181 spectra), we sweep neighbors one rank at a time up to $K_{\text{nbr}}=70$ on MassSpecGym and $K_{\text{nbr}}=291$ on NPLIB1 and deduplicate across anchors so that both datasets gather approximately one million unique neighbor structures (1,004,194 and 975,467 molecules after held-out connectivity exclusion). For MassSpecGym, we uniformly retain 2,461,365 simulated neighbor spectra as $\mathcal D_{\text{nbr}}$ specifically to complement the 2,538,635 query-conditioned spectra, rounding the combined Phase~1 synthetic pool ($\mathcal D_{\text{qry, spec}}\cup\mathcal D_{\text{nbr}}$) to an exact 5,000,000 spectra with an approximately balanced split. For NPLIB1, simulating the 975,467 neighbor structures across the five collision energies of their anchor spectra and deduplicating repeated molecule--condition tuples yields 5,551,565 spectra (13,205,630 Phase~1 synthetic spectra in total alongside $\mathcal D_{\text{qry, spec}}$). Similarly, for the query-independent baselines MIST \textit{4M-aug.}\ and MIST \textit{2M-aug.}, simulating each compatible structure under 20 canonical settings (two adducts, $[\text{M}+\text{H}]^+$ and $[\text{M}+\text{Na}]^+$; two instruments, Orbitrap and QTOF; and five collision energies) produces 78,450,460 spectra from the 3,922,523 model-compatible structures in the refined-4M MassSpecGym collection and 40,000,000 spectra from 2,000,000 compatible PubChem molecules for NPLIB1. Thus, all non-round corpus totals arise deterministically from mass-window candidate availability, cross-query condition deduplication, compatibility filtering, or complementing the pool to a target round budget.

For decoder pretraining (Section~\ref{sec:pretrain}), we construct $\mathcal D_{\text{mol}}$ by pooling all entries across the \texttt{train}, \texttt{validation}, and \texttt{test} splits of the SAFE-GPT dataset (\texttt{datamol-io/safe-gpt} v2)~\citep{noutahi2024safe}, which aggregates ZINC20 and UniChem compounds into approximately 1.17 billion unique molecules ($\sim$933M \texttt{train}, $\sim$117M \texttt{validation}, and $\sim$117M \texttt{test}, referred to in aggregate as $\sim$1.1 billion molecules in \citet{noutahi2024safe} and Section~\ref{sec:pretrain}). Because SAFE-GPT's upstream splits partition unlabeled structures solely for unconditional language-model perplexity evaluation and carry no mass-spectrometry annotations, combining all three splits introduces no benchmark leakage: prior to both pretraining and mid-training ($\mathcal D_{\text{mid}}$, a 100M-molecule uniform subsample), we strictly exclude every molecule matching any MassSpecGym or NPLIB1 validation or test structure by 14-character InChIKey connectivity, and discard invalid conversions or sequences exceeding the 512-token context limit. Post-training correction targets come from labeled training structures; their candidate neighbors are described in Appendix~\ref{app:decoder}.

\subsection{Forward simulator}
\label{app:forward}

GLACIER ($\hat y = G(x;a,u)$ in Section~\ref{sec:ttt}) predicts fragments and intensities from a molecular graph $x$, conditioned on molecular formula, adduct $a$, and acquisition conditions $u$ (instrument and collision energy)~\citep{wang2026glacier}. We train one simulator on each benchmark's labeled training split and keep it fixed during encoder adaptation and decoder training. Each model uses hidden width 256, five graph-encoding layers, four fragment-decoder layers, and three layers in each intensity module. The fragment decoder has 200 slots and permits up to six broken bonds per fragment. Fragment atom assignments supply the structural evidence used in correction.

Training combines cosine spectral loss with MAGMa fragment supervision weighted by 0.1. AdamW uses learning rate $4\times10^{-4}$, zero weight decay, and per-device batch size 32. Annotated fragments supply intensity training during the first 2,500 updates; their contribution then decays by 0.9 every 2,500 updates. The learning rate warms up over 2,000 updates and decays by 0.9 every 5,000 updates thereafter. Training runs for at most 200 epochs, with validation-loss checkpoint selection and early-stopping patience five after epoch 20. NPLIB1 adds retrieval fine-tuning against formula-matched and graph-mutated decoys, using learning rate $2.7\times10^{-4}$ and an entropy-based ranking loss. Architectural and optimization hyperparameters follow the standard GLACIER configuration~\citep{wang2026glacier} validated on held-out validation spectra. Because the simulator remains an imperfect predictor, agreement with its predicted fragments serves as structural guidance rather than a guarantee of correctness.

\subsection{Baseline encoders and generation protocols}
\label{app:mist-versions}
\label{app:denovo-runs}

Our FRIGID and MS-GPT re-evaluations share the corrected MIST implementation described by \citet{liu2026massspecgymwild}, removing the inherited attention-mask error that made predictions depend on batch padding. We evaluate each decoder with MIST \textit{4M/2M-aug.}\ and with \sourmist under the shared evaluation convention of Appendix~\ref{app:selection} (14-character planar InChIKey without tautomer canonicalization; 2048-bit ECFP4 Tanimoto). Published reference results are identified separately in Table~\ref{tab:denovo-baselines} and retain their original evaluation conventions.

MS-GPT draws 100 candidates per query and uses the same candidate ranking procedure in arXiv v2 manuscript (formula match, generation frequency, and posterior similarity, followed by local-edit formula repair to top-10) on both MIST \textit{4M/2M-aug.}\ and \sourmist~\citep{zhao2026msgpt}. For \sourmist, we rerun MS-GPT's posterior calibration and continuation-adapter training using its official step horizons (1,000 on NPLIB1 and 3,000 on MassSpecGym). Because MS-GPT's native evaluator additionally applies RDKit tautomer canonicalization (adding 1.2--1.8 points), Table~\ref{tab:denovo-baselines} scores its outputs under our non-canonicalized convention to match the evaluation protocol used for all other methods; re-scoring our MIST \textit{4M/2M-aug.}\ predictions with MS-GPT's native evaluator recovers 17.34\%/27.84\% on NPLIB1 and 10.18\%/13.40\% on MassSpecGym, within 0.25 points of its published values (17.09\%/27.59\% and 10.22\%/13.21\%). FRIGID-base reports the initial 128 proposals; FRIGID adds 24 ICEBERG-guided rounds, with up to 12 parents, eight masked variants per parent, and masking probability 0.75~\citep{bohde2026frigid}. Encoder comparisons use the two FRIGID-base rows at the same generation budget, whereas comparisons with full FRIGID evaluate the complete systems including their respective forward simulators.

\acronym-base and \acronym-full use the same dataset-specific molecular decoders across both encoder settings. Binary fingerprint prefixes from MIST \textit{4M-aug.}\ and MIST \textit{2M-aug.}\ use validation-calibrated thresholds of 0.176 and 0.201, respectively, and prefixes from \sourmist use 0.213. Because decoder mid-training explicitly perturbs fingerprints across $R=20$ thresholds spanning $[0.07, 0.24]$ (Section~\ref{sec:midtrain}), downstream generation accuracy is insensitive to small shifts around these validation-selected thresholds. Generation budgets and candidate ranking are detailed in Appendix~\ref{app:inference}.

\section{Spectral encoder training}
\label{app:encoder}
\label{app:retrieval}

\subsection{Representation and objective}
\label{app:encoder_objective}
MIST represents a spectrum $y$ with up to ten fragment-formula peaks and a precursor token~\citep{goldman2023mist}. Across both benchmarks, we use a unified 72.3M-parameter architecture with hidden width 1024, four peak-attention layers, four pairwise formula-difference refinement layers (retaining pairwise differences only when all nonzero element-count differences share the same sign), 16 attention heads, and dropout 0.1, without the optional instrument embedding or MAGMa head. Intermediate fingerprint readouts have widths $d'\in\{256, 512, 1024, 2048\}$, followed by the final $d=4096$-bit output $\hat z = E_\theta(y)\in[0,1]^d$. Thresholding $\hat z^{\text{bin}}_j=\mathbf 1\{\hat z_j\geq\tau\}$ is applied only at evaluation or decoder-conditioning time, whereas training operates directly on the continuous probabilities $\hat z$.

Writing $C(\hat z,z)$ for cosine similarity and $T(\hat z,z)=\sum_{j=1}^d \hat z_j z_j / \max\{\sum_{j=1}^d(\hat z_j+z_j-\hat z_j z_j),10^{-8}\}$ for soft (unrounded) Tanimoto similarity, the Phase~1 spectrum-side objective (Section~\ref{sec:synthetic}) is
\begin{equation}
 \begin{aligned}
 \ell_{\text{fp, Phase 1}}(E_\theta(y),z)
 &=1-C(E_\theta(y),z)+0.1\bigl[1-T(E_\theta(y),z)\bigr]\\
 &\quad+0.4\sum_{d'\in\{256,512,1024,2048\}}
       \bigl[1-C(E_{\theta,[d']}(y),z_{[d']})\bigr].
 \end{aligned}
 \label{eq:fp-loss}
\end{equation}
Here, $E_{\theta,[d']}(y)\in[0,1]^{d'}$ denotes MIST's coarse-to-fine intermediate fingerprint readout at width $d'$ (produced from the pooled spectrum representation via progressive gated sigmoid layers spanning $256$ to $d=4096$), $z_{[d']}$ folds the binary target fingerprint $z\in\{0,1\}^d$ to width $d'$ via a bitwise OR over indices sharing the same remainder modulo $d'$, and intermediate losses are summed. This is the same loss as is used to train the base MIST encoder. The Phase~2 fingerprint loss (Section~\ref{sec:pseudo}) uses only the soft Tanimoto distance, $\ell_{\text{fp, Phase 2}}(E_\theta(y),z) = 1-T(E_\theta(y),z)$, evaluated against structural pseudo-labels $z_i^\star$ on $\mathcal D_{\text{qry, fp}}(\mathcal Q)$ and ground-truth fingerprints on $\mathcal D_{\text{real}}$ (Eq.~\ref{eq:adapt}).

For stochastic spectral augmentation $\tilde y\sim\mathcal A(y)$, base training and Phase~1 perturb each spectrum with probability 0.5 by independently dropping fragment peaks with probability 0.1 and multiplying intensities by log-normal noise (log standard deviation 0.2), renormalizing intensities while retaining the precursor token. Phase~2 instead drops each fragment peak with probability 0.7 on every view without intensity noise while holding the fingerprint target fixed, encouraging consistent predictions across partial fragment subsets of each observed query. Objective term weights and augmentation rates were selected on validation spectra, and performance is insensitive to moderate variations around these values.

\subsection{Shared encoder}

The query-independent baselines (MIST \textit{4M/2M-aug.}) train from random initialization with the settings in Table~\ref{tab:base-settings}; the step counts (478,850 and 244,150) and warmup horizons (9,577 and 4,883) correspond to 50 epochs and 1 epoch, respectively, over the synthetic pools at a global synthetic batch size of $4\times2048=8{,}192$, paired with $\sim$3.5\% and $\sim$10\% real training rehearsal. Validation spectra select the best EMA checkpoint and fingerprint binarization threshold. For \sourmist, Phase~1 ($E_\theta^0\to E_\theta^1$) fine-tunes from MIST \textit{No-aug.}\ and samples jointly from $\mathcal D_{\text{qry, spec}}(\mathcal Q)$, $\mathcal D_{\text{nbr}}$, and $\mathcal D_{\text{real}}$ using the recipe in Table~\ref{tab:encoder-settings}.
\vspace{-15pt}
\begin{table}[htbp]
\caption{MIST \textit{4M/2M-aug.}\ training with query-independent synthetic augmentation. Batch sizes are per device across four GPUs.}
\label{tab:base-settings}
\centering
\small
\begin{tabular*}{\textwidth}{@{\extracolsep{\fill}}lrr@{}}
\toprule
Setting & MassSpecGym & NPLIB1 \\
\midrule
Synthetic / real batch (per GPU) & 2,048 / 75 & 2,048 / 225 \\
Optimizer & Adam & AdamW \\
Peak learning rate & $2\times10^{-4}$ & $2\times10^{-4}$ \\
Weight decay & $10^{-6}$ & $10^{-6}$ \\
Training steps (50 synthetic epochs) & 478,850 & 244,150 \\
Warmup steps (1 synthetic epoch) & 9,577 & 4,883 \\
EMA decay & 0.997497 & 0.999 \\
\bottomrule
\end{tabular*}
\vspace{-25pt}
\end{table}

\begin{table}[htbp]
\caption{Shared \sourmist training settings. Each phase runs on one GPU with four gradient accumulation steps. Phase~1 query ($\mathcal D_{\text{qry, spec}}$) and training-neighbor ($\mathcal D_{\text{nbr}}$) entries are synthetic spectra; Phase~2 query entries ($\mathcal D_{\text{qry, fp}}$) are experimental query spectra paired with fingerprint pseudo-labels.}
\label{tab:encoder-settings}
\centering
\small
\begin{tabular*}{\textwidth}{@{\extracolsep{\fill}}lrr@{}}
\toprule
Setting & MassSpecGym & NPLIB1 \\
\midrule
Phase 1 query / train-neighbor / real microbatch & 461 / 230 / 77 & 230 / 461 / 77 \\
Phase 1 accumulation / effective batch & 4 / 3,072 & 4 / 3,072 \\
Phase 1 optimizer & AdamW & AdamW \\
Phase 1 steps & 80,000 & 30,000 \\
Phase 1 learning rate & $3.75\times10^{-4}$ & $3.75\times10^{-4}$ \\
Phase 1 weight decay & $10^{-6}$ & $10^{-6}$ \\
Phase 1 warmup / schedule horizon & 250 / 120,000 & 250 / 120,000 \\
Phase 1 EMA decay & 0.9995 & 0.999 \\
\midrule
Phase 2 pseudo-query / real microbatch & 245 / 5 & 24 / 1 \\
Phase 2 accumulation / effective batch & 4 / 1,000 & 4 / 100 \\
Phase 2 optimizer & Adam & Adam \\
Phase 2 steps & 500 & 400 \\
Phase 2 learning rate & $2\times10^{-5}$ & $2\times10^{-5}$ \\
Phase 2 weight decay & $10^{-7}$ & $10^{-7}$ \\
Phase 2 warmup / schedule horizon & 400 / 4,000 & 400 / 4,000 \\
Phase 2 EMA decay & 0.98061 & 0.98061 \\
\bottomrule
\end{tabular*}
\end{table}
The microbatch integers in Table~\ref{tab:encoder-settings} discretize target mixing ratios into a microbatch of 768 (effective batch 3,072): 60\% query-conditioned synthetic, 30\% training-neighbor synthetic (a 2:1 synthetic split), and 10\% real rehearsal on MassSpecGym (461 / 230 / 77), and 30\%, 60\% (a 1:2 synthetic split), and 10\% on NPLIB1 (230 / 461 / 77); these sampling-ratio hyperparameters are selected on validation spectra and encoder performance is not sensitive to moderate variations around them. Phase~2 similarly uses 98\%:2\% (245 / 5, effective batch 1,000) and 96\%:4\% (24 / 1, effective batch 100) sampling ratios, implementing the real-rehearsal weight $\lambda_{\text{real}}$ in Eq.~\ref{eq:adapt}. Phase~1 runs for 80,000 updates on MassSpecGym and 30,000 on NPLIB1; Phase~2 ($E_\theta^1\to E_\theta^2$) initializes from the Phase~1 EMA weights, resets the optimizer and EMA (using an EMA decay of $0.98061$ along the initial segment of a 4,000-step cosine schedule), and returns the final EMA weights. Both phases clip gradients at norm 5; Phase~1 uses bfloat16 and Phase~2 uses float32. Update horizons, learning rates, and EMA decays were likewise selected via validation experiments, and downstream fingerprint Tanimoto is not sensitive to moderate changes around these settings.

To construct Phase~2 pseudo-labels (Section~\ref{sec:pseudo}), we retain up to 64 candidates in both the spectral ranking $\mathcal R(y_i)$ (Eq.~\ref{eq:query}) and the Phase~1 fingerprint ranking $\mathcal F(y_i)$ (scored by soft Tanimoto $T(E_\theta^1(y_i), z(x))$), and fuse them via equal reciprocal-rank fusion $rr_i(x)$ with the standard constant $\kappa=60$~\citep{cormack2009reciprocal}. From the top $K_{\text{med}}=\min(10, |\mathcal C_i|)$ fused candidates $x_{i,1},\ldots,x_{i,K_{\text{med}}}$, we instantiate the medoid rule of Section~\ref{sec:pseudo} with rank-tiebreak bonus $\eta=0.02$:
\begin{equation}
 k^\star=\argmax_{1\leq k\leq K_{\text{med}}}
 \left[
  \frac{1}{\max(K_{\text{med}}-1,1)}\sum_{k'\ne k}T\bigl(z(x_{i,k}),z(x_{i,k'})\bigr)
  +\frac{0.02}{k}
 \right],
 \qquad z_i^\star=z(x_{i,k^\star}),
 \label{eq:bulk-medoid}
\end{equation}
where $\max(K_{\text{med}}-1,1)$ guards against singleton candidate lists. The small $\eta/k$ term breaks ties in favor of higher fused ranks when structural centrality is comparable. Pseudo-labels are computed once and held fixed throughout Phase~2; $\kappa=60$, $K_{\text{med}}=10$, and $\eta=0.02$ remain fixed across both benchmarks without per-dataset tuning, and validation ablations confirm insensitivity to these constants. Query ground-truth structures and target fingerprints never enter candidate ranking, pseudo-label selection, or optimization.

For standalone encoder evaluation, we calibrate a single binarization threshold $\tau$ on validation spectra by matching the total predicted active-bit count to the validation target count, yielding $\tau=0.148$ for MassSpecGym and $\tau=0.179$ for NPLIB1 (distinct from the decoder-prefix thresholds in Appendix~\ref{app:denovo-runs}).

\subsection{Synthetic-data scaling study}
\label{app:synthetic-scaling}

Figure~\ref{fig:scaling} compares query-independent random augmentation with the two-phase \acronym augmentation procedure on MassSpecGym, reporting standalone encoder fingerprint Tanimoto similarity (left) and downstream one-shot \textit{de novo} exact recovery (Acc@1) with the MassSpecGym \acronym-base decoder (right). Figure~\ref{fig:scaling-random-phase2} extends the encoder comparison by applying \acronym Phase~2 directly to the random-augmentation checkpoints, and Appendix~\ref{app:d1-scaling} (Table~\ref{tab:scaling-values}) reports the numerical values and phase-interaction analysis for all plotted series across both figures. All encoders use the same corrected MIST architecture with 72,296,996 parameters and predict 4096-bit, radius-2 Morgan fingerprints without chirality. Evaluation uses all 17,556 test spectra, representing 2,997 molecular connectivities, and encoder evaluation reports binary fingerprint Tanimoto averaged over spectra. For each evaluated checkpoint, a single prediction threshold is calibrated on the 19,429 validation spectra by matching the total predicted active-bit count to the target count, then held fixed on the test set.

\paragraph{Synthetic-data budget.}
The horizontal axis counts the total number of unique synthetic augmentation pairs, comprising simulated spectrum--fingerprint records in Phase~1 (including both query-conditioned and training-neighbor records for \acronym) and query--pseudo-label pairs in Phase~2. Different acquisition conditions for the same molecule count as separate records. This count excludes experimental training spectra and repeated minibatch presentations during optimization. We decouple the two phases of encoder augmentation into Phase~1 alone (light pink) and Phase~1 and~2 combined (dark pink). The displayed positive Phase~1 budgets are $N\in\{1{,}000,\allowbreak 5{,}000,\allowbreak 10{,}000,\allowbreak 62{,}500,\allowbreak 250{,}000,\allowbreak 10^6,\allowbreak 5\times10^6,\allowbreak 10^7\}$ simulated records; series incorporating Phase~2 add the 17,556 unique query--pseudo-label pairs in $\mathcal D_{\text{qry, fp}}(\mathcal Q)$ and are therefore plotted at $N + 17{,}556$ pairs. Optimization step budgets remain fixed across all pool sizes $N$ (up to 30,000 updates in Phase~1, plus 500 updates in Phase~2), separating synthetic data volume and selection from total training compute. The no-augmentation point represents zero synthetic records and is placed separately from the logarithmic positive-count axis.

\paragraph{Random augmentation.}
We construct nested random subsets from a PubChem atlas containing 104,300,613 molecules. Before sampling, we exclude the union of MassSpecGym and NPLIB1 validation and test connectivities, identified by the first 14 InChIKey characters, together with failed records and structures incompatible with the model's atom-count or formula representation limits. Molecules are ordered by a deterministic randomized hash with seed 20260921. Each selected molecule contributes 20 spectra generated by the MassSpecGym GLACIER model: two adducts, $[\text{M}+\text{H}]^+$ and $[\text{M}+\text{Na}]^+$; two instrument settings, Orbitrap and QTOF; and five collision energies, 10, 20, 30, 40, and 50~eV. Subsets are sampled at the molecule level and retain all 20 simulated spectra per selected molecule ($N/20$ molecules at budget $N$), so the largest displayed random budget contains 500,000 molecules and ten million spectrum--fingerprint pairs. This control samples from the filtered full PubChem atlas rather than the refined four-million-molecule collection used by MIST \textit{4M-aug.}\ elsewhere in the paper.

\paragraph{\acronym-selected augmentation.}
For each scaling setting, we construct query-conditioned ($\mathcal D_{\text{qry, spec}}$) and training-neighbor ($\mathcal D_{\text{nbr}}$) subsets using different query and training-neighbor budgets, following the procedures in Appendix~\ref{app:sources}. The query-conditioned source retrieves molecular candidates for the observed test spectra. Candidates within the precursor-mass window are ranked by spectral cosine similarity under the query's adduct and instrument conditions. The training-neighbor source retrieves molecular structures by fingerprint Tanimoto similarity to labeled training molecules. The query and training-neighbor budgets control the amount of data contributed by these two sources at each scale. Selected structures are paired with their molecular fingerprints and spectra simulated under the corresponding acquisition conditions, including collision energies of 10, 20, 30, 40, and 50~eV. Repeated molecule--adduct--instrument--energy tuples are deduplicated when assembling the synthetic records. The resulting query-conditioned and training-neighbor records together form the Phase~1 synthetic dataset for that setting, whose size is measured by the total number of unique spectrum--fingerprint pairs. Varying the two source budgets therefore yields synthetic subsets of different sizes. Training batch proportions remain fixed across scaling settings.

\paragraph{Phase~1 training.}
Both augmented conditions fine-tune from MIST \textit{No-aug.} for 30,000 optimizer updates with seed 20260920. Each update accumulates four microbatches (effective batch size 3,072). A random-augmentation microbatch contains 691 synthetic records and 77 experimental training records; a \acronym microbatch contains 461 query-conditioned synthetic records, 230 training-neighbor synthetic records, and the same 77 experimental records, matching Table~\ref{tab:encoder-settings}. Both conditions use $\ell_{\text{fp, Phase 1}}$ in Eq.~\ref{eq:fp-loss}, AdamW with peak learning rate $3.75\times10^{-4}$ and weight decay $10^{-6}$, 250 warmup updates, a cosine schedule with a 120,000-update horizon, gradient clipping at norm 5, bfloat16 precision, and EMA decay 0.9995. Input augmentation $\mathcal A(y)$ is applied with probability 0.5, independently dropping fragment peaks with probability 0.1 and adding log-normal intensity noise with log standard deviation 0.2. Validation is performed every 3,000 updates, and the EMA checkpoint with the highest validation mean Tanimoto is selected. These scaling runs therefore use a shorter Phase~1 budget than the 80,000-update MassSpecGym encoder used for the main benchmark results.

\paragraph{Phase~2 adaptation.}
Each Phase~2 run (\acronym Phase~1+2, as well as the Random + \acronym Phase~2 control in Figure~\ref{fig:scaling-random-phase2}) applies 500 updates of the shared Phase~2 procedure, initialized from that budget's validation-selected Phase~1 EMA checkpoint $E_\theta^1$. Pseudo-labels are constructed once from the complete observed test spectra via equal reciprocal-rank fusion ($\kappa=60$) between spectral retrieval $\mathcal R(y_i)$ and $E_\theta^1$ fingerprint retrieval $\mathcal F(y_i)$, followed by the $K_{\text{med}}=10$ fingerprint medoid with rank bonus $\eta=0.02$ (Eq.~\ref{eq:bulk-medoid}). All 17,556 test queries participate in this shared adaptation, contributing 17,556 unique query--pseudo-label pairs to the horizontal-axis data budget ($N + 17{,}556$). Each microbatch contains 245 query--pseudo-label pairs and five labeled experimental training pairs, with four accumulation steps per update. We use seed 20260913, Adam with learning rate $2\times10^{-5}$ and weight decay $10^{-7}$, 400 warmup updates, a 4,000-update cosine-schedule horizon, EMA decay 0.98061, and the Phase~2 soft Tanimoto loss $\ell_{\text{fp, Phase 2}}(E_\theta(y),z)=1-T(E_\theta(y),z)$. Every training view independently drops each fragment peak with probability 0.7, retains the precursor token, and uses no intensity noise. Evaluating the final EMA $E_\theta^2$ after 500 updates corresponds to 490,000 minibatch query--pseudo-label presentations ($\approx 28$ passes over those 17,556 unique pairs, excluded from the horizontal-axis pair count) at every synthetic-data budget. Ground-truth query target fingerprints never enter candidate scoring, pseudo-label construction, or adaptation losses.

\paragraph{No-augmentation reference.}
The MIST \textit{No-aug.}\ reference value of 0.264 comes from the real-only MIST model with the same architecture. It uses Adam with learning rate $5\times10^{-5}$, batch size 1,024, and no peak dropping or intensity jitter. Within each of three confirmation runs, the checkpoint is selected by validation performance; the run with the median best validation score supplies the reference model, selected at update 5,000.

\subsection{Single-query adaptation}
\label{app:per-sample}
\label{app:subset}

Single-query adaptation ($|\mathcal Q|=1$) starts each query independently from the shared MIST \textit{4M-aug.}\ or MIST \textit{2M-aug.}\ base encoder $E_\theta^0$ and discards all updated parameters and optimizer states after predicting that query's fingerprint. The recipe and update budgets in Table~\ref{tab:per-sample-settings} remain fixed across queries: microbatch counts discretize target source proportions into a batch size of 64 in Phase~1 (45 / 13 / 6 on MassSpecGym; 12 / 24 / 19 / 9 on NPLIB1) and 50 or 25 in Phase~2 (49 / 1 and 24 / 1), while pool limits reflect per-query simulation caps ($320 = 64\times5$ collision energies on MassSpecGym, or power-of-two retrieval caps on NPLIB1). Phase~1 uses AdamW with learning rate $3.75\times10^{-4}$, weight decay $10^{-6}$, EMA decay 0.99, and $\ell_{\text{fp, Phase 1}}$ (Eq.~\ref{eq:fp-loss}). On NPLIB1, a query-local training-neighbor pool (2,048 rows selected via $\kappa=60$ RRF between spectral similarity and $E_\theta^0$ fingerprint similarity) is combined with a 100,000-row global neighbor sample.

Denoting the base encoder by $E_\theta^0$ and the query-specific Phase~1 EMA encoder by $E_\theta^1$, candidate fingerprint ranking in $\mathcal F(y_i)$ uses the blended prediction $0.25E_\theta^0(y_i)+0.75E_\theta^1(y_i)$. After equal-RRF fusion ($\kappa=60$, up to 64 candidates per list), we select the local medoid $z_i^\star$ from the top $K_{\text{med}}=10$ candidates with $\eta=0.02$ via Eq.~\ref{eq:bulk-medoid}, and form the softened Phase~2 target
\begin{equation}
 \bar z_i=(1-\gamma)\bigl[0.25E_\theta^0(y_i)
                         +0.75E_\theta^1(y_i)\bigr]
             +\gamma z_i^\star.
 \label{eq:local-target}
\end{equation}
Phase~2 initializes from $E_\theta^1$ and minimizes the soft Tanimoto loss $\ell_{\text{fp, Phase 2}}(E_\theta(\tilde y_i),\bar z_i)=1-T(E_\theta(\tilde y_i),\bar z_i)$ on augmented query views $\tilde y_i\sim\mathcal A(y_i)$ alongside real-spectrum rehearsal from $\mathcal D_{\text{real}}$. The resulting Phase~2 EMA encoder $E_\theta^2$ is thresholded directly without a further blend (the calibrated thresholds are numerically smaller than in bulk adaptation because short updates toward the soft target $\bar z_i$ produce more conservative marginal probabilities). All adaptation hyperparameters, blend weights, and binarization thresholds were calibrated on held-out validation queries and exhibit low sensitivity to moderate perturbations. If query-synthetic candidates are unavailable (16 NPLIB1 queries), the unadapted $E_\theta^0(y_i)$ prediction is retained and the query remains in the evaluation denominator.
\begin{table}[htbp]
\caption{Single-query adaptation from MIST \textit{4M/2M-aug.} Pool sizes are maximum numbers of spectral rows per query. Both phases update all encoder parameters.}
\label{tab:per-sample-settings}
\centering
\small
\begin{tabular*}{\textwidth}{@{\extracolsep{\fill}}lrr@{}}
\toprule
Setting & MassSpecGym & NPLIB1 \\
\midrule
Query-synthetic pool / microbatch & 320 / 45 & 8,192 / 12 \\
Training-neighbor pool / microbatch & 10,000 / 13 & 2,048 / 24 (retrieved) \\
Additional global-neighbor pool / microbatch & -- & 100,000 / 19 \\
Real-training pool / microbatch & 1,000 / 6 & 1,000 / 9 \\
Phase 1 updates & 128 & 384 \\
Phase 1 warmup / schedule horizon & 8 / 512 & 8 / 1,024 \\
\midrule
Hard-medoid weight $\gamma$ & 0.10 & 0.25 \\
Phase 2 query / real microbatch & 49 / 1 & 24 / 1 \\
Phase 2 gradient accumulation & 4 & 4 \\
Phase 2 updates & 16 & 96 \\
Phase 2 optimizer & Adam & Adam \\
Phase 2 learning rate & $10^{-4}$ & $2\times10^{-5}$ \\
Phase 2 weight decay & $10^{-7}$ & $10^{-7}$ \\
Phase 2 warmup / schedule horizon & 4 / 4,000 & 4 / 4,000 \\
Phase 2 EMA decay & 0.98061 & 0.98061 \\
Calibrated prediction threshold $\tau$ & 0.0507 & 0.0104 \\
\bottomrule
\end{tabular*}
\end{table}
For adaptation from MIST \textit{4M-aug.}, MassSpecGym evaluation uses a fixed 1,000-spectrum subset matched to the full test set's baseline-score distribution and molecular and spectral covariates, constructed without consulting adapted outcomes; NPLIB1 evaluates all 819 test spectra. The paired initialization/adaptation means are 0.4321/0.5353 on MassSpecGym and 0.5327/0.5627 on NPLIB1, giving relative gains of 23.88\% and 5.64\% (Table~\ref{tab:per-sample-audit}). Standalone initialization rows in Table~\ref{tab:per-sample-audit} report full-test means and therefore need not match the subset baseline identically; the MIST \textit{No-aug.}\ controls likewise use fixed evaluation cohorts. Because shared and single-query adaptation start from different initializations and mixtures, their comparison characterizes two practical deployment modes rather than isolating pooling alone.

\subsection{Transfer to MVP and FLARE}
\label{app:encoder-transfer}

To obtain MVP$^{\acronym}$ and FLARE$^{\acronym}$ (Section~\ref{sec:adaptation-modes}, Table~\ref{tab:encoder-audit}), we train MVP and FLARE with Phase~1 spectrum-side synthetic pairs while retaining their native representations and contrastive objectives~\citep{chen2026mvp,chen2026flare}. MVP$^{\acronym}$ uses 250,000 synthetic rows and FLARE$^{\acronym}$ uses 62,500 (selected on the MassSpecGym validation split, with retrieval accuracy insensitive to nearby pool budgets), combining query-conditioned ($\mathcal D_{\text{qry, spec}}$) and training-neighbor ($\mathcal D_{\text{nbr}}$) rows in the same 461:230 (2:1) ratio with validation and test connectivities excluded. Each minibatch samples distinct structures and then one spectrum per structure, preventing replicate spectra of the same molecule from acting as contrastive negatives. Neither model applies the MIST Phase~2 pseudo-label objective.

MVP$^{\acronym}$ jointly trains molecular-graph, molecular-fingerprint, individual-spectrum, and consensus-spectrum views with all six pairwise contrastive losses, at temperature 0.05. Formula encoders use two transformer layers and 512-dimensional outputs. Training starts from random initialization and uses 400,000 Adam updates, learning rate $7\times10^{-5}$, zero weight decay, and batches of 48 real plus 16 synthetic structures. The reported consensus view pools spectra sharing a molecular identity in the benchmark metadata; it requires known replicate groups. Retrieval uses cosine similarity to the molecular-graph embedding and retains all 2,909,859 official query--candidate pairs, with ties broken by candidate order.

FLARE$^{\acronym}$ retains its bidirectional peak--atom alignment objective and released initialization, inheriting FLARE's published optimizer hyperparameters~\citep{chen2026flare} without re-tuning: 120,000 Adam steps, batch size 512, learning rate $2.88134\times10^{-6}$, weight decay $1.83762\times10^{-5}$, and a 691:77 ($\approx$90\%:10\%) synthetic-to-real sampling ratio. Both encoders evaluate these fixed endpoints and retain their backbone-specific evaluation conventions: FLARE uses up to 60 peaks, 20-ppm tolerance, relative-intensity threshold 0.001, and worst-rank tie handling over 2,823,799 individual-spectrum query--candidate pairs.

\section{Molecular decoder training and inference}
\label{app:midtrain}

\subsection{Pretraining and fingerprint perturbation}

The molecular decoder $D_\phi$ (Section~\ref{sec:decoder}) is a 208-million-parameter causal transformer with 16 layers, hidden width 1024, 16 attention heads, feed-forward width 4096, and context length 512. It uses GELU activations, learned positional embeddings, pre-layer normalization, tied input/output embeddings, and dropout 0.1. We extend the SAFE tokenizer with $d=4096$ fingerprint-bit tokens and three conditioning markers. Conditioning prefixes encode the molecular formula $F(x)$ and active fingerprint bits ($z(x)$ in Eq.~\ref{eq:pretrain} or $\tilde z$ in Eq.~\ref{eq:midtrain}); only the target SAFE sequence $x=(x_1,\ldots,x_L)$ (including its end token) contributes to the negative log-likelihood loss.

Pretraining ($\mathcal D_{\text{mol}}$) and mid-training ($\mathcal D_{\text{mid}}$) use structure-derived formulae, fingerprints, and SAFE sequences without experimental spectra as decoder inputs; labeled spectra are used solely to fit the perturbation model $\Pi(\tilde z\mid z)$ in Eq.~\ref{eq:midtrain-corruption}. Specifically, across $R=20$ evenly spaced rounding thresholds $\tau_r\in[0.07,0.24]$, we estimate bitwise active-bit retention rates $\alpha_{rj}$ and inactive-bit false-positive rates $\beta_{rj}$ from continuous predictions $\hat z = E^2_{\theta}(y)\in[0,1]^d$ of the post-augmented encoder on $\mathcal D_{\text{real}}$ and held-out validation spectra $\mathcal D_{\text{val}}$ (excluding any structures present in $\mathcal D_{\text{real}}$). For each bit $j\in\{1,\ldots,d\}$ on $\mathcal D_{\text{real}}$, let $N_j^+ = \sum_{(y,z)\in\mathcal D_{\text{real}}} z_j$ and $N_j^- = |\mathcal D_{\text{real}}| - N_j^+$ denote the active and inactive bit counts, and let $c_{rj}^+ = \sum_{(y,z)\in\mathcal D_{\text{real}}} z_j\mathbf 1\{\hat z_j \ge \tau_r\}$ and $c_{rj}^- = \sum_{(y,z)\in\mathcal D_{\text{real}}} (1-z_j)\mathbf 1\{\hat z_j \ge \tau_r\}$ denote the corresponding retained active-bit and false-positive counts, with pooled training rates $\bar\alpha_r = (\sum_{j=1}^d c_{rj}^+)/(\sum_{j=1}^d N_j^+)$ and $\bar\beta_r = (\sum_{j=1}^d c_{rj}^-)/(\sum_{j=1}^d N_j^-)$. Sparse per-bit counts are smoothed toward these global rates with pseudocount strength $\nu$ selected from $\{1,5,20,100\}$,
\begin{equation}
 \tilde\alpha_{rj} = \frac{c_{rj}^+ + \nu\bar\alpha_r}{N_j^+ + \nu},
 \qquad
 \tilde\beta_{rj} = \frac{c_{rj}^- + \nu\bar\beta_r}{N_j^- + \nu},
 \label{eq:midtrain-smoothing}
\end{equation}
where $\nu$ minimizes the class-balanced Bernoulli negative log-likelihood on $\mathcal D_{\text{val}}$ (the equal average of active-bit and inactive-bit negative log-likelihoods across all $R$ thresholds). Because $\mathcal D_{\text{real}}$ participates in encoder rehearsal, uncalibrated training rates overestimate out-of-sample retention ($\bar\alpha_r\in[0.902,0.909]$ on MassSpecGym and $[0.942,0.943]$ on NPLIB1) and underestimate false positives ($\bar\beta_r \le 9.6\times10^{-4}$). We therefore apply separate threshold-specific logit offsets $\Delta_r^+,\Delta_r^-\in\mathbb R$ preserving relative bit-level predictability while calibrating aggregate retention and false-positive rates on $\mathcal D_{\text{val}}$:
\begin{equation}
 \alpha_{rj} = \sigma\!\left(\operatorname{logit}(\tilde\alpha_{rj}) + \Delta_r^+\right),
 \qquad
 \beta_{rj} = \sigma\!\left(\operatorname{logit}(\tilde\beta_{rj}) + \Delta_r^-\right),
 \label{eq:midtrain-calibration}
\end{equation}
where $\sigma(u)=(1+e^{-u})^{-1}$, $\operatorname{logit}(p)=\log(p/(1-p))$ (clipped to $[10^{-6},1-10^{-6}]$), and $(\Delta_r^+,\Delta_r^-)$ are solved by bisection so that the validation-incidence-weighted means $(\sum_{j=1}^d w_j^+\alpha_{rj})/(\sum_{j=1}^d w_j^+)$ and $(\sum_{j=1}^d w_j^-\beta_{rj})/(\sum_{j=1}^d w_j^-)$, with $w_j^+=\sum_{(y,z)\in\mathcal D_{\text{val}}} z_j$ and $w_j^-=|\mathcal D_{\text{val}}|-w_j^+$, match the empirical validation aggregate rates $\alpha_r^{\text{val}} = (\sum_{(y,z)\in\mathcal D_{\text{val}}}\sum_{j=1}^d z_j\mathbf 1\{\hat z_j\ge\tau_r\})/(\sum_{j=1}^d w_j^+)$ and $\beta_r^{\text{val}} = (\sum_{(y,z)\in\mathcal D_{\text{val}}}\sum_{j=1}^d (1-z_j)\mathbf 1\{\hat z_j\ge\tau_r\})/(\sum_{j=1}^d w_j^-)$.

Validation selection chooses $\nu=1$ on MassSpecGym (194,119 training spectra) and $\nu=100$ on NPLIB1 (9,181 training spectra, where 576 bits have fewer than 10 positive training occurrences). As $\tau_r$ increases from $0.07$ to $0.24$ on MassSpecGym, the fitted offsets shift from $(\Delta_1^+,\Delta_1^-)=(-3.01,+2.48)$ to $(\Delta_{20}^+,\Delta_{20}^-)=(-3.09,+2.84)$, yielding calibrated incidence-weighted retention rates $\alpha_r^{\text{val}}$ from $0.538$ to $0.492$ and false-positive rates $\beta_r^{\text{val}}$ from $9.7\times10^{-3}$ to $6.5\times10^{-3}$ (retaining $34.2$ to $31.3$ of $63.7$ mean active bits per validation molecule while adding $39.3$ to $26.2$ false-positive bits across inactive positions); across all $(r,j)$, individual bit rates span $\alpha_{rj}\in[3.8\times10^{-5},0.998]$ (interquartile range $[0.013,0.271]$) and $\beta_{rj}\in[1.2\times10^{-5},0.686]$ (interquartile range $[1.4\times10^{-4},6.5\times10^{-3}]$). On NPLIB1, the offsets shift from $(-2.86,+3.32)$ to $(-3.04,+3.90)$, giving $\alpha_r^{\text{val}}$ from $0.730$ to $0.698$ and $\beta_r^{\text{val}}$ from $4.2\times10^{-3}$ to $2.8\times10^{-3}$ (retaining $32.0$ to $30.6$ of $43.8$ mean active bits while adding $17.2$ to $11.4$ false-positive bits per molecule), with bitwise rates spanning $\alpha_{rj}\in[0.085,0.988]$ (interquartile range $[0.287,0.509]$) and $\beta_{rj}\in[3.9\times10^{-5},0.392]$ (interquartile range $[4.3\times10^{-5},3.0\times10^{-3}]$).

During mid-training, we retain the exact fingerprint ($\tilde z=z$) with probability $\rho=0.2$, and otherwise draw $r\sim\operatorname{Unif}\{1,\ldots,R\}$ once per molecule and sample each bit independently from $\operatorname{Bern}(\tilde z_j; z_j\alpha_{rj}+(1-z_j)\beta_{rj})$ (Eq.~\ref{eq:midtrain-corruption}), keeping the target structure $x$ unchanged. Sampling $r$ per molecule captures variation in overall prediction quality across thresholds, although conditional bit independence does not model higher-order inter-bit correlations. Validation checks confirm that mid-training gains are insensitive to small variations in $\rho$, $R$, or the threshold interval $[0.07,0.24]$.
\begin{table}[htbp]
\caption{\acronym decoder training settings. Mid-training runs share the pretrained $D_\phi$ initialization and use dataset-specific encoder error models $\Pi(\tilde z\mid z)$. Post-training ($D_{\phi,\psi}$) starts from the corresponding mid-trained decoder (MassSpecGym / NPLIB1 steps shown where they differ).}
\label{tab:decoder-settings}
\centering
\small
\begin{tabular*}{\textwidth}{@{\extracolsep{\fill}}lrrr@{}}
\toprule
Setting & Pretraining & Mid-training & Post-training \\
\midrule
Devices (GPUs) & 6 & 4 & 4 \\
Per-device batch & 64 & 32 & 16 \\
Gradient accumulation & 5 & 10 & 2 \\
Global batch & 1,920 & 1,280 & 128 \\
Optimizer steps & 500,000 & 78,125 & 12,000 / 8,000 \\
Peak learning rate & $3\times10^{-4}$ & $3\times10^{-5}$ & $10^{-3}$ \\
Warmup steps & 50,000 & 2,000 & 600 / 400 \\
Weight decay & 0 & 0 & 0 \\
Trainable layers & 16 & 16 & 2 appended ($\psi$) \\
\bottomrule
\end{tabular*}
\end{table}
All decoder stages use AdamW ($\beta_1=0.9$, $\beta_2=0.999$, $\epsilon=10^{-8}$), cosine learning-rate decay, bfloat16 precision, and gradient clipping at norm 1. Pretraining processes $500{,}000\times1{,}920=960$ million molecular presentations streamed from the $\sim$1.17-billion-molecule $\mathcal D_{\text{mol}}$ corpus, and each dataset-specific mid-training run processes $78{,}125\times1{,}280=100$ million presentations over $\mathcal D_{\text{mid}}$. Optimization budgets and learning rates in Table~\ref{tab:decoder-settings} were validated on held-out validation spectra, and we evaluate the terminal checkpoints without test-set checkpoint selection.

\subsection{Learning from synthetic correction pairs}
\label{app:decoder}

Post-training (Section~\ref{sec:posttrain}) pairs each labeled training spectrum $(y,x)$ (with adduct $a$ and conditions $u$) with an incorrect molecular neighbor $x'$ and supervises recovery of $x$. To assemble synthetic trajectory pools of comparable million-pair scale despite NPLIB1's smaller training set, we retrieve up to 64 fingerprint neighbors per MassSpecGym training reference and up to 176 per NPLIB1 reference, exclude exact connectivity matches to $x$, and retain pairs with Tanimoto similarity $T(z(x'),z(x))\in[0.2,0.98]$ (candidates need not share the target formula $F$). Simulating $G(x';a,u)$ and filtering invalid conversions yields the exact realized pools of 1,648,746 MassSpecGym and 1,030,051 NPLIB1 correction examples. Each example supervises a single revision step; iterative refinement at test time composes this learned operator.

To construct the feedback sequence $e(y,x')$, observed and simulated spectra ($y$ and $G(x';a,u)$) are normalized to their maximum intensities; we retain up to 100 peaks above relative intensity 0.01, exclude the precursor region, and match peaks one-to-one within 20~ppm. With matched simulated fragments $M$, unmatched simulated fragments $U$, intensities $I_q$, and GLACIER fragment atom masks $A_q$, each atom $b$ of $x'$ receives consistency score $v_b=\sum_{q\in M}I_q\mathbf 1\{b\in A_q\}-\sum_{q\in U}I_q\mathbf 1\{b\in A_q\}$, normalized by $\max_{b'}|v_{b'}|$. Unmatched observed peaks contribute their assigned subformulae and binned intensities. Tokenizing up to 16 lowest-scoring edit cues, 12 highest-scoring keep cues, and 12 unexplained observed peaks forms $e(y,x')$, from which $D_{\phi,\psi}(x\mid F,\hat z,x',e(y,x'))$ (with encoder prefix $\hat z=E_\theta(y)$) autoregressively predicts the complete corrected SAFE sequence $x$ without ground-truth fingerprints or target-derived graph edits in the input.

Architecturally, post-training freezes all pretrained/mid-trained parameters $\phi$ and introduces trainable parameters $\psi$ comprising two appended transformer blocks (with output residual projections zero-initialized so $D_{\phi,\psi}$ initially acts as $D_\phi$) and 308 feedback-token embeddings. Alongside $\mathcal L_{\text{corr}}(\psi)$ in Eq.~\ref{eq:correction}, we apply an auxiliary contrastive margin loss on half of each batch comparing the mean token negative log-likelihood $n^+$ under genuine feedback $e(y,x')$ against $n^-$ under a corrupted control (reversing edit/keep cues and perturbing missing-peak tokens): $\mathcal L_{\text{post}}(\psi)=\mathcal L_{\text{corr}}(\psi)+0.25\,\mathbb E[\operatorname{softplus}(0.2+n^+-n^-)]$. The neighbor similarity bounds, cue budgets, and auxiliary loss constants ($0.25$, margin $0.2$) were chosen on validation spectra, held fixed across both benchmarks without per-dataset tuning, and show low sensitivity in validation ablations. Decoder parameters $(\phi,\psi)$ remain fixed at test time.

\subsection{Generation and candidate ranking}
\label{app:inference}

\acronym-base uses deterministic beam search with 50 beams and at most 256 new tokens. Candidates are parsed, canonicalized without stereochemistry, and deduplicated by connectivity. Formula-matching candidates are preferred; if none match, valid candidates provide a fallback. \acronym-full applies one correction round to up to eight parents in MassSpecGym and NPLIB1, with eight beams per parent. Revised structures are simulated and merged with the parent pool.

We rank this deduplicated union in ascending order of
\begin{equation}
 s_{\text{rank}}(x)=\frac{a(x)}{\max(1,K-1)}
      +w_{\text{spec}}d_{\text{spec}}\bigl(y,G(x)\bigr)
      +w_{\text{fp}}\bigl[1-T(\hat z,z(x))\bigr]
      +b_{\text{rev}}\mathbf 1\{x\text{ is revised}\},
 \label{eq:rerank}
\end{equation}
where $K=50$ is the initial beam budget, $\hat z$ is the thresholded encoder fingerprint prefix, $G(x)\equiv G(x;a,u)$ denotes the simulated spectrum under the query's adduct and acquisition conditions, and $a(x)$ is the zero-based initial beam rank (or, for a revised candidate, its parent's rank plus $(r_{\text{beam}}+1)/5$ for zero-based correction beam index $r_{\text{beam}}$). For precursor-removed binned spectra normalized to unit total intensity, $d_{\text{spec}}(y,y')=[2H((y+y')/2)-H(y)-H(y')]/\log4\in[0,1]$ is the normalized Jensen--Shannon spectral distance with Shannon entropy $H(y)=-\sum_m y_m\log y_m$. The ranking weights $(w_{\text{spec}},w_{\text{fp}},b_{\text{rev}})$ are selected on validation spectra as $(0.2,2.0,0)$ for MassSpecGym and $(0.5,0.5,-0.05)$ for NPLIB1 (reflecting stronger retrieval-tuned GLACIER spectral discrimination on NPLIB1), and we retain at most $K=50$ candidates. Validation sweeps indicate that \textit{de novo} recovery is insensitive to moderate changes in $(w_{\text{spec}},w_{\text{fp}},b_{\text{rev}})$ and parent/beam budgets, all of which remain fixed during test evaluation. Because ranking and truncation operate over the merged pool, additional rounds need not monotonically increase recovery.

\setlength{\textfloatsep}{10pt plus 2pt minus 2pt}
\setlength{\floatsep}{8pt plus 2pt minus 2pt}
\setlength{\intextsep}{8pt plus 2pt minus 2pt}
\renewcommand{\topfraction}{0.95}
\renewcommand{\bottomfraction}{0.90}
\renewcommand{\textfraction}{0.05}
\renewcommand{\floatpagefraction}{0.80}
\section{Supplementary results and computation}
\label{app:decoder-ablation}

\subsection{Encoder augmentation improvement}
\label{app:encoder-ablation}
We examine encoder synthetic-data scaling along three dimensions: Appendix~\ref{app:d1-scaling} reports how fingerprint reconstruction and one-shot \textit{de novo} recovery scale with the synthetic data budget on MassSpecGym (Figure~\ref{fig:scaling-random-phase2} and Table~\ref{tab:scaling-values}), Appendix~\ref{app:d1-coverage} stratifies compound-level encoder gains by synthetic structural coverage across MassSpecGym and NPLIB1 (Figure~\ref{fig:app_synthetic_struct_coverage}), and Appendix~\ref{app:d1-sim} stratifies end-to-end \acronym-base accuracy by maximum structural similarity to the decoder-pretraining corpus and Phase~1 synthetic sources (Table~\ref{tab:accuracy_by_structural_similarity}).

\subsubsection{Scaling relationship between data budget and encoder improvement}
\label{app:d1-scaling}

Table~\ref{tab:scaling-values} lists the numerical values for all MassSpecGym scaling curves in Figure~\ref{fig:scaling} and Figure~\ref{fig:scaling-random-phase2} (experimental protocol in Appendix~\ref{app:synthetic-scaling}). Random augmentation remains below the unaugmented MIST \textit{No-aug.}\ reference ($0.264$ Tanimoto, $0.006\%$ Acc@1) through $N = 250{,}000$ ($0.262$ Tanimoto), peaks at $N = 5\times10^6$ ($0.328$ Tanimoto, $1.077\%$ Acc@1), and degrades at $10^7$ ($0.291$ Tanimoto, $0.325\%$ Acc@1). By contrast, query-conditioned \acronym Phase~1 already surpasses the $5\times10^6$ random-augmentation peak at $N = 62{,}500$ ($0.345$ Tanimoto, $3.321\%$ Acc@1, using $80\times$ fewer synthetic spectra) and improves monotonically across the full range to $0.442$ Tanimoto at $10^7$. Adding the 17,556 Phase~2 medoid pseudo-label pairs (\acronym Phase~1+2) yields a consistent gain of $+0.055$ to $+0.078$ Tanimoto across budgets (and $+2.7$ to $+3.8$ percentage points in \acronym-base Top-1 accuracy), reaching $0.507$ Tanimoto and $15.448\%$ one-shot Acc@1 at $N = 5\times10^6$ before plateauing at $10^7$ ($0.505$ Tanimoto, $15.379\%$ Acc@1) as the query-conditioned and training-neighbor pools are further expanded to 10 million pairs (Appendix~\ref{app:synthetic-scaling}).

\begin{wrapfigure}{l}{0.50\textwidth}
\vspace{-10pt}
\centering
\includegraphics[width=\linewidth]{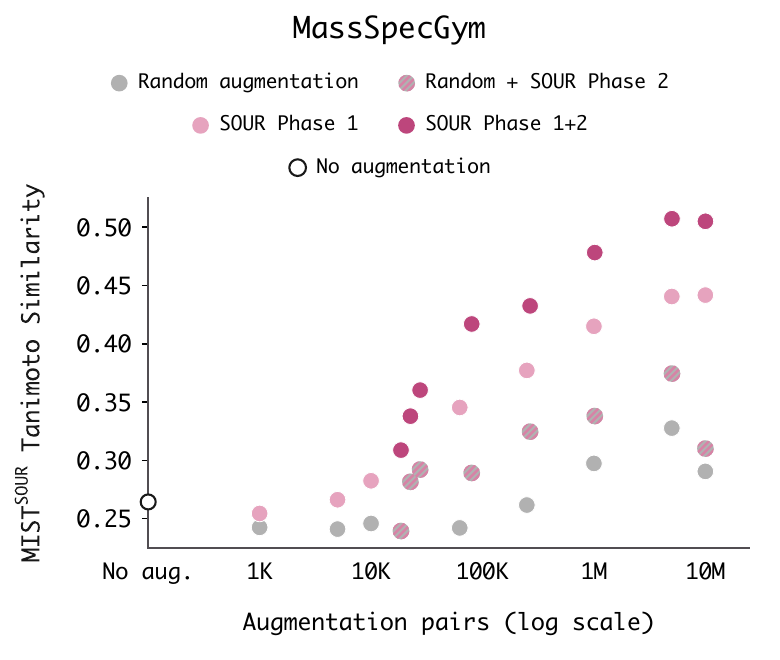}
\vspace{-20pt}
\caption{Applying \acronym Phase~2 to random-augmentation encoders across synthetic budgets on MassSpecGym. Random augmentation and \acronym Phase~1 use $N$; Phase~2 series add the 17,556 pairs in $\mathcal D_{\text{qry, fp}}(\mathcal Q)$ ($N + 17{,}556$).}
\label{fig:scaling-random-phase2}
\vspace{-10pt}
\end{wrapfigure}
Figure~\ref{fig:scaling-random-phase2} further isolates how Phase~2 interacts with the preceding Phase~1 encoder. Applying \acronym Phase~2 to random-augmentation checkpoints improves Tanimoto similarity by $+0.019$ to $+0.063$ for $N \ge 5{,}000$ (peaking at $0.374$ at $N = 5\times10^6$), showing that adapting directly on peak-dropped views of the observed query spectra helps reduce simulator-to-experiment discrepancy even after query-independent Phase~1 training. At the same time, Phase~2 remains bounded by $E_\theta^1$, which both initializes optimization and supplies the fingerprint predictions $E_\theta^1(y_i)$ used to rank candidates in $\mathcal F(y_i)$ prior to reciprocal-rank fusion and medoid selection: at $N = 1{,}000$, where random Phase~1 falls below the unaugmented reference ($0.243$ vs.\ $0.264$), Phase~2 slightly decreases similarity to $0.239$, and when random Phase~1 degrades from $5\times10^6$ to $10^7$ ($0.328$ to $0.291$), Random + \acronym Phase~2 drops from $0.374$ to $0.310$, trailing \acronym Phase~1 alone at $250{,}000$ pairs ($0.377$). Query-conditioned Phase~1 provides cleaner structural neighborhoods across all budgets, enabling reliable medoid pseudo-labels for Phase~2.

\begin{table}[!htb]
\caption{Numerical values for the MassSpecGym synthetic-data scaling study in Figure~\ref{fig:scaling} and Figure~\ref{fig:scaling-random-phase2}, with all metrics reported to three decimal places. Random augmentation and \acronym Phase~1 use the Phase-1 synthetic budget $N$ on the horizontal axis, whereas series incorporating Phase~2 include the 17,556 query--pseudo-label pairs in $\mathcal D_{\text{qry, fp}}(\mathcal Q)$ and use $N + 17{,}556$. For the unaugmented MIST \textit{No-aug.}\ reference ($0$ pairs), MIST Tanimoto similarity is 0.264 and \acronym-base Top-1 accuracy is 0.006\% ($1/17{,}556$).}
\label{tab:scaling-values}
\centering
\footnotesize
\setlength{\tabcolsep}{3pt}
\begin{tabular*}{\textwidth}{@{\extracolsep{\fill}}*{9}{c}@{}}
\toprule
\multicolumn{2}{c}{Synthetic Budget} & \multicolumn{4}{c}{MIST Tanimoto Similarity} & \multicolumn{3}{c}{\acronym-base Top-1 Accuracy (\%)} \\
\cmidrule(lr){1-2}\cmidrule(lr){3-6}\cmidrule(lr){7-9}
\makecell[c]{Phase-1\\pairs $N$} & \makecell[c]{With Phase 2\\($N+17{,}556$)} & \makecell[c]{Random\\aug.} & \makecell[c]{Random +\\\acronym Phase 2} & \makecell[c]{\acronym\\Phase 1} & \makecell[c]{\acronym\\Phase 1+2} & \makecell[c]{Random\\aug.} & \makecell[c]{\acronym\\Phase 1} & \makecell[c]{\acronym\\Phase 1+2} \\
\midrule
0 (\textit{No-aug.}) & -- & \multicolumn{4}{c}{0.264} & \multicolumn{3}{c}{0.006} \\
\midrule
1,000 & 18,556 & 0.243 & 0.239 & 0.254 & 0.309 & 0.000 & 0.518 & 3.389 \\
5,000 & 22,556 & 0.241 & 0.282 & 0.266 & 0.338 & 0.023 & 0.473 & 4.004 \\
10,000 & 27,556 & 0.246 & 0.292 & 0.282 & 0.360 & 0.023 & 1.435 & 5.263 \\
62,500 & 80,056 & 0.242 & 0.289 & 0.345 & 0.417 & 0.000 & 3.321 & 6.943 \\
250,000 & 267,556 & 0.262 & 0.325 & 0.377 & 0.432 & 0.091 & 5.588 & 8.863 \\
1,000,000 & 1,017,556 & 0.297 & 0.338 & 0.415 & 0.478 & 0.461 & 9.552 & 12.298 \\
5,000,000 & 5,017,556 & 0.328 & 0.374 & 0.441 & 0.507 & 1.077 & 11.711 & 15.448 \\
10,000,000 & 10,017,556 & 0.291 & 0.310 & 0.442 & 0.505 & 0.325 & 11.626 & 15.379 \\
\bottomrule
\end{tabular*}
\end{table}

\subsubsection{Encoder improvement versus synthetic structural coverage}
\label{app:d1-coverage}

For each unique test compound ($N=2{,}997$ on MassSpecGym; $N=714$ on NPLIB1), we separately count the number of distinct Phase~1 synthetic structures (deduplicated by 14-character planar InChIKey connectivity) in the greedy training-neighbor pool $\mathcal M_{\text{nbr}}$ (from $\mathcal D_{\text{nbr}}$, top row) and the spectrum-retrieved query pool $\mathcal M_{\text{qry}}$ (from $\mathcal D_{\text{qry, spec}}$, bottom row) that have a ground-truth Tanimoto similarity of $\geq$ 0.50 to the target compound. Similarities were computed using 4096-bit binary Morgan fingerprints with radius 2 and stereochemistry ignored (Figure~\ref{fig:app_synthetic_struct_coverage}). Test compounds were grouped into bins containing 0, 1--9, 10--99, 100--999, or $\geq 1{,}000$ similar structures. For a given query compound, molecules retrieved by another query compound still count toward the binning.

\begin{figure}[!htb]
    \centering
    \includegraphics[width=\linewidth]{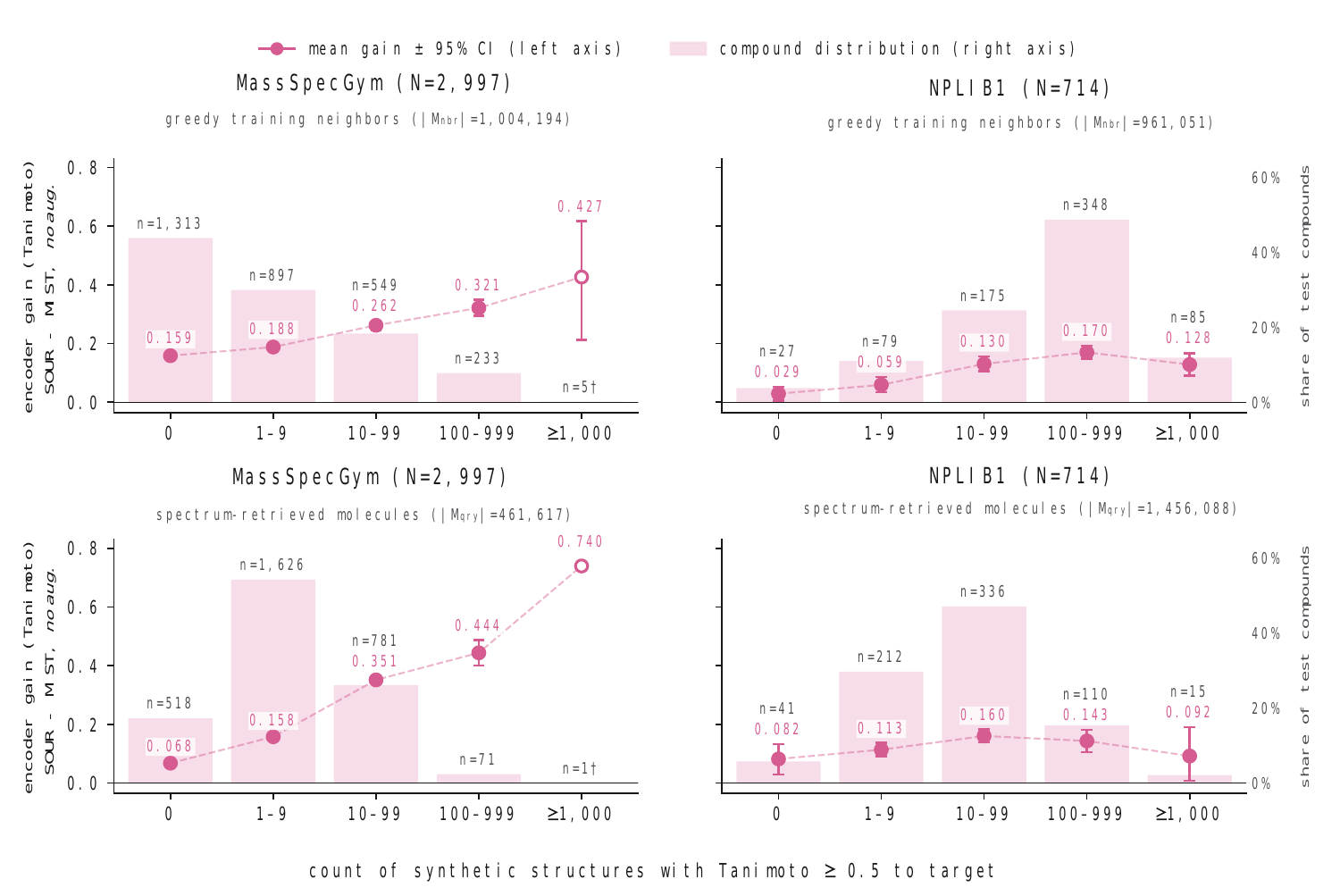}
    \vspace{-10pt}
    \caption{Stratification of encoder fingerprint Tanimoto gain (\sourmist minus MIST \textit{No-aug.}) by Phase~1 synthetic structural coverage on MassSpecGym (left) and NPLIB1 (right). Test compounds are binned by the number of distinct synthetic structures with Morgan Tanimoto $\geq 0.50$ to the target in the training-neighbor pool $\mathcal M_{\text{nbr}}$ (top) and spectrum-retrieved pool $\mathcal M_{\text{qry}}$ (bottom). Points show compound-weighted mean gains with 95\% bootstrap confidence intervals (left axis); bars show test-compound shares and counts (right axis; $\dagger$ marks bins with $n<10$).}
    \label{fig:app_synthetic_struct_coverage}
\end{figure}

Within each bin, we report the mean improvement in encoder fingerprint Tanimoto for \sourmist relative to MIST without augmentation. Paired score differences were first averaged across each compound's spectra, then averaged across compounds with equal weight. Dark-pink points and numerical labels show these mean gains; error bars indicate 95\% percentile confidence intervals from 5,000 paired compound-bootstrap samples. Pale bars show the proportion of test compounds in each bin, with sample counts annotated. Hollow markers ($\dagger$) flag bins containing fewer than ten compounds; bins with a single compound have no such interval to plot.

On MassSpecGym, where benchmark splits separate test from training structures by MCES distance, training-neighbor expansion ($\mathcal M_{\text{nbr}}$) leaves 43.8\% of test compounds ($1{,}313/2{,}997$) with zero synthetic structures above $0.50$ Tanimoto. Query-conditioned spectral retrieval ($\mathcal M_{\text{qry}}$) reduces this uncovered fraction to 17.3\% ($518/2{,}997$) while using fewer than half as many distinct structures ($461{,}617$ vs.\ $1{,}004{,}194$). Mean encoder gain increases monotonically with local structural coverage under both pools, rising from $+0.068$ ($0$ query-retrieved neighbors) to $+0.158$ ($1\text{--}9$), $+0.351$ ($10\text{--}99$), and $+0.444$ ($100\text{--}999$), while compounds with zero training neighbors ($n=1{,}313$) still gain $+0.159$ on average through query-conditioned retrieval and Phase~2 adaptation. On NPLIB1, where test compounds lie closer to the training distribution, both $\mathcal M_{\text{nbr}}$ (96.2\% with $\geq 1$ similar structure) and $\mathcal M_{\text{qry}}$ (94.3\%) cover nearly all test compounds; gains rise from $+0.029$ and $+0.082$ in the zero-neighbor bins to $+0.170$ and $+0.160$ across $10\text{--}999$ neighbors before moderating at $\geq 1{,}000$ neighbors ($+0.128$ and $+0.092$), where MIST without augmentation already benefits from dense experimental training coverage.

\subsubsection{End-to-end structure elucidation accuracy binned by maximum structural similarity to synthetic neighbors and decoder pretraining set}
\label{app:d1-sim}

\begin{table}[H]
\centering
\small
\caption{
Exact-match accuracy (\%) of \acronym-base stratified by maximum structural similarity
to the eligible decoder-pretraining corpus and the pooled Phase~1
synthetic-source molecules.
Similarity is computed between ground-truth structures using 4096-bit ECFP4.
Parentheses report unique molecule counts as
$n_{\text{dec}}/n_{\text{syn}}$; memberships differ between
the two reference-based stratifications.
}
\label{tab:accuracy_by_structural_similarity}
\begin{tabular}{@{}lrrrr@{}}
\toprule
Max.\ similarity ($n_{\text{dec}}/n_{\text{syn}}$)
& \multicolumn{2}{c}{Decoder pretraining}
& \multicolumn{2}{c}{P1 synthetic sources} \\
\cmidrule(lr){2-3}\cmidrule(lr){4-5}
& Acc@1 & Acc@10 & Acc@1 & Acc@10 \\
\midrule
\multicolumn{5}{@{}l}{\textbf{MassSpecGym}} \\
$<0.5$       (57/300)      &  1.0 &  1.0 &  0.2 &  0.8 \\
$[0.5,0.7)$  (636/968)     &  5.7 &  9.2 &  3.9 &  5.8 \\
$[0.7,0.9)$  (1,587/1,420) &  7.0 & 13.8 & 14.4 & 20.7 \\
$\geq 0.9$   (717/309)     & 31.6 & 40.0 & 36.5 & 50.1 \\
\midrule
\multicolumn{5}{@{}l}{\textbf{NPLIB1}} \\
$<0.5$       (8/6)        &  0.0 &  0.0 &  0.0 &  0.0 \\
$[0.5,0.7)$  (99/82)      & 14.3 & 28.6 &  3.4 &  8.0 \\
$[0.7,0.9)$  (352/332)    & 21.1 & 33.2 & 19.2 & 29.7 \\
$\geq 0.9$   (255/294)    & 29.1 & 46.1 & 32.0 & 52.2 \\
\bottomrule
\end{tabular}
\end{table}

\subsection{Decoder mid-training}

Table~\ref{tab:perturbation-ablation} evaluates fingerprint-perturbation mid-training on NPLIB1 and MassSpecGym while holding the final \sourmist encoders ($E_\theta^2$), validation-calibrated fingerprint threshold (0.213), target formulae, beam-50 generation budget, and predicted-fingerprint ranking fixed. Comparing the pretrained molecular decoder ($D_\phi$ trained on $\mathcal D_{\text{mol}}$ only) against the intermediate (5,000 steps) and final (78,125 steps, used in \acronym-base) mid-training checkpoints under $\Pi(\tilde z\mid z)$ isolates the benefit of adapting $D_\phi$ to imperfect encoder fingerprint predictions across both benchmarks.
\begin{table}[htbp]
\caption{Controlled decoder mid-training comparison on NPLIB1 and MassSpecGym. The \sourmist encoders, fingerprint inputs, candidate ranking rule, and beam-50 generation budget are held fixed across stages. Accuracy is in percent.}
\label{tab:perturbation-ablation}
\centering
\small
\setlength{\tabcolsep}{3pt}
\begin{tabular*}{\textwidth}{@{\extracolsep{\fill}}l*{4}{c}@{\hspace{7pt}}*{4}{c}@{}}
\toprule
& \multicolumn{4}{c}{NPLIB1} & \multicolumn{4}{c}{MassSpecGym} \\
\cmidrule(lr){2-5}\cmidrule(lr){6-9}
Decoder stage & {\fontsize{8}{10}\selectfont Acc@1} & {\fontsize{8}{10}\selectfont Tani@1} & {\fontsize{8}{10}\selectfont Acc@10} & {\fontsize{8}{10}\selectfont Tani@10} & {\fontsize{8}{10}\selectfont Acc@1} & {\fontsize{8}{10}\selectfont Tani@1} & {\fontsize{8}{10}\selectfont Acc@10} & {\fontsize{8}{10}\selectfont Tani@10} \\
\midrule
Molecular pretraining only & 21.86 & 0.60 & 27.72 & 0.63 & 15.73 & 0.52 & 18.44 & 0.53 \\
\quad + 5,000 mid-training steps & 23.08 & 0.60 & 37.36 & 0.67 & 17.34 & 0.52 & 24.15 & 0.56 \\
Final mid-training ckpt.\ (78,125 steps) & 23.20 & 0.61 & 37.36 & 0.67 & 17.09 & 0.52 & 24.06 & 0.56 \\
\bottomrule
\end{tabular*}
\end{table}

\subsection{Correction and candidate selection}

Table~\ref{tab:correction-ablation} decomposes the performance gains from \acronym-base to \acronym-full across NPLIB1 and MassSpecGym. Starting from the initial beam-50 candidates decoded by \acronym-base and ranked by \sourmist fingerprint similarity, we separately evaluate applying the GLACIER spectral--fingerprint hybrid reranker (Eq.~\ref{eq:rerank}) without structural revision and applying one round of feedback-guided refinement ranked solely by \sourmist fingerprint similarity without GLACIER reranking. Combining one refinement round with hybrid reranking (\acronym-full) achieves the highest exact-match recovery on both benchmarks while trading a modest amount of average Tanimoto similarity, whereas a second refinement round brings negligible additional gain relative to its simulation and decoding cost.
\begin{table}[htbp]
\caption{Ablation of candidate ranking and iterative refinement with the final \sourmist encoders. Accuracy is in percent. Starting from \acronym-base (beam-50 decoding ranked by predicted fingerprint similarity), ``+ GLACIER hybrid ranking only'' reranks the initial \acronym-base candidates with Eq.~\ref{eq:rerank} without generating revisions, whereas ``+ one-round refinement only'' performs one round of GLACIER-guided revision (decoding eight beams for each of the top eight initial candidates) and ranks the merged candidate set by \sourmist fingerprint similarity alone. \acronym-full combines one round of refinement with hybrid reranking over the merged candidate set, and ``+ second round'' adds a second refinement round.}
\label{tab:correction-ablation}
\centering
\small
\setlength{\tabcolsep}{3pt}
\begin{tabular*}{\textwidth}{@{\extracolsep{\fill}}l*{4}{c}@{\hspace{7pt}}*{4}{c}@{}}
\toprule
& \multicolumn{4}{c}{NPLIB1} & \multicolumn{4}{c}{MassSpecGym} \\
\cmidrule(lr){2-5}\cmidrule(lr){6-9}
Setting & {\fontsize{8}{10}\selectfont Acc@1} & {\fontsize{8}{10}\selectfont Tani@1} & {\fontsize{8}{10}\selectfont Acc@10} & {\fontsize{8}{10}\selectfont Tani@10} & {\fontsize{8}{10}\selectfont Acc@1} & {\fontsize{8}{10}\selectfont Tani@1} & {\fontsize{8}{10}\selectfont Acc@10} & {\fontsize{8}{10}\selectfont Tani@10} \\
\midrule
\acronym-base & 23.20 & 0.61 & 37.36 & 0.67 & 17.09 & 0.52 & 24.06 & 0.56 \\
\quad + GLACIER hybrid ranking only & 25.64 & 0.61 & 38.10 & 0.68 & 16.75 & 0.52 & 24.15 & 0.56 \\
\quad + one-round refinement only & 25.15 & 0.60 & 39.19 & 0.66 & 17.77 & 0.50 & 24.48 & 0.54 \\
\acronym-full (one round) & 27.35 & 0.61 & 40.42 & 0.67 & 17.98 & 0.50 & 24.70 & 0.54 \\
\quad + second round & 27.35 & 0.61 & 40.54 & 0.67 & 17.98 & 0.50 & 24.82 & 0.54 \\
\bottomrule
\end{tabular*}
\end{table}

\subsection{Adaptation with experimental neighbors}
\label{app:real-neighbor-ttt}

As a control, we apply the real-neighbor tuning strategy of \citet{mismetti2025ttt} to MIST. We cluster normalized test fingerprint predictions into 500 groups and choose the spectrum nearest each centroid. For each representative, the encoder retrieves 64 experimental training spectra by cosine similarity and takes one supervised update. Representations are refreshed every 50 updates. AdamW uses learning rate $5\times10^{-5}$ with decay 0.995 per update, zero weight decay, and the native MIST fingerprint loss $\ell_{\text{fp, Phase 1}}$ (Eq.~\ref{eq:fp-loss}). The run ends after 500 updates, with thresholds calibrated on validation spectra.

Figure~\ref{fig:mist-real-neighbor-ttt} shows the full-test trajectory on MassSpecGym. At the fixed 500-update endpoint, mean fingerprint Tanimoto changes from 0.2643 to 0.2666 for MIST \textit{No-aug.}\ and from 0.4331 to 0.4316 for MIST \textit{4M-aug.} Under this budget, retrieved experimental neighbors alone provide negligible improvement over either initialization.

\begin{figure}[htbp]
\centering
\includegraphics[width=0.92\textwidth]{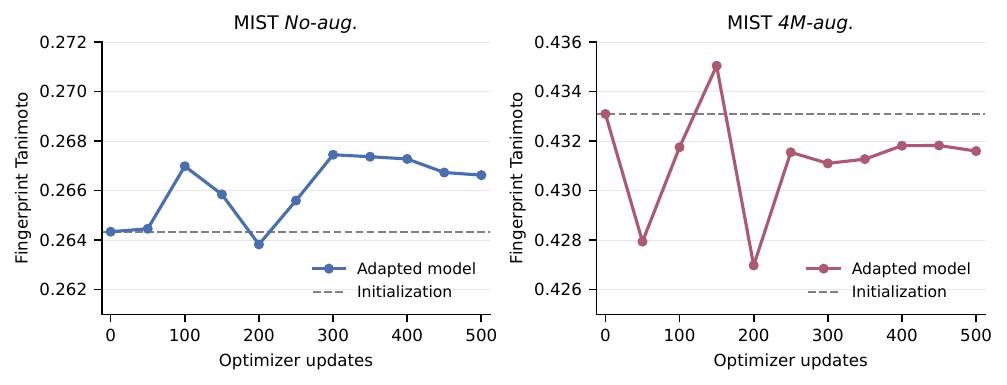}
\caption{Real-neighbor adaptation on MassSpecGym over a fixed 500-update budget. Each point evaluates all 17,556 test spectra. Dashed lines mark the initialization; the panels have equal vertical spans.}
\label{fig:mist-real-neighbor-ttt}
\end{figure}

\subsection{Computational cost}
\label{app:compute}

\begin{table}[t]
\centering
\caption{Estimated core computational cost per test spectrum on an NVIDIA RTX PRO 6000, in seconds. \acronym-full includes inference, test-conditioned synthetic generation, and encoder training. Appendix~\ref{app:compute} details the calculation and scope.}
\label{tab:training-compute}
\setlength{\tabcolsep}{4pt}
\resizebox{\linewidth}{!}{%
\begin{tabular}{lrrrrrrrrrr}
\toprule
& MSNovelist & MS-BART & MADGEN
& \shortstack{DiffMS\\(100 candidates)}
& \shortstack{FRIGID\\(25 rounds)}
& \shortstack{MS-GPT\\(100 candidates)}
& \multicolumn{4}{c}{\acronym-full} \\
\cmidrule(lr){8-11}
Dataset & & & & & & &
\shortstack{Inference\\and correction} &
\shortstack{Synthetic\\generation} &
\shortstack{Phase 1 and\\Phase 2 training} &
\textbf{Total} \\
\midrule
NPLIB1
& 0.031 & 0.98 & 3.77 & 32.58 & 162.40 & 2.21
& 2.99 & 5.52 & 5.60 & \textbf{14.11} \\
MassSpecGym
& 0.036 & 0.53 & 7.25 & 55.59 & 232.68 & 9.05
& 3.61 & 0.097 & 0.70 & \textbf{4.41} \\
\bottomrule
\end{tabular}%
}
\vspace{-10pt}
\end{table}
% \vspace{-10pt}

Table~\ref{tab:training-compute} reports estimated core computational cost per test spectrum using an NVIDIA RTX PRO 6000 Blackwell Server Edition as the reference device. For \acronym-full, we include molecular inference and correction, generation of test-conditioned synthetic spectra, and both phases of shared encoder training. Let $N_{\text{test}}$ denote the number of test spectra, $N_{\text{syn}}$ the number of test-conditioned synthetic spectra, $\bar{t}_{\text{syn}}$ the measured generation time per synthetic spectrum, and $T_{\text{train}}$ the total encoder optimization time. We calculate
\begin{equation}
C_{\text{total}}
=
C_{\text{inference}}
+
\frac{N_{\text{syn}}\bar{t}_{\text{syn}}}{N_{\text{test}}}
+
\frac{T_{\text{train}}}{N_{\text{test}}},
\label{eq:deployment-cost}
\end{equation}
where $N_{\text{test}}=819$ for NPLIB1 and $N_{\text{test}}=17{,}556$ for MassSpecGym.

\paragraph{Inference and correction.}
We retain the component timing convention of Figure~\ref{fig:inference-cost}: MSNovelist and MS-BART use 100 beams, MADGEN uses 50 candidates, DiffMS uses 100 candidates, FRIGID uses 128 candidates over 25 generation rounds, and MS-GPT uses 100 candidates (Figure~\ref{fig:inference-cost} sweeps MS-GPT across 60, 100, 200, 300, and 500 candidates). For MS-GPT, per-spectrum latency sums single-spectrum GPU generation on an RTX PRO 6000 (batch size 1 with exact key--value caching; 0.59~s on NPLIB1 and 0.84~s on MassSpecGym at 100 candidates) and single-core CPU ranking with formula repair (mean $1.62 \pm 0.28$~s, median 0.12~s over all 819 NPLIB1 spectra; mean $8.21 \pm 0.81$~s, median 0.90~s over 1,000 random MassSpecGym spectra), giving the 2.21~s and 9.05~s totals in Table~\ref{tab:training-compute}. For \acronym-full, beam search uses width 50, followed by one correction round with up to eight parents and beam width eight per parent, giving 2.990 and 3.612 seconds per spectrum on NPLIB1 and MassSpecGym, respectively. These timings already include GLACIER forward simulation for candidate feedback, which is therefore not double-counted under synthetic training-data generation.

\paragraph{Test-conditioned synthetic generation.}
Whereas training-neighbor spectra ($\mathcal D_{\text{nbr}}$) depend only on $\mathcal D_{\text{real}}$ and are generated once offline prior to test time, test-conditioned synthetic generation accounts for the full query-conditioned pools $\mathcal D_{\text{qry, spec}}(\mathcal Q)$ containing $N_{\text{syn}}=7{,}654{,}065$ synthetic spectra for NPLIB1 and $N_{\text{syn}}=2{,}538{,}635$ for MassSpecGym. We uniformly sample 2,048 physical rows from each pool (seed 20260926) and time the native GLACIER forward simulator in FP32 with batch size 256, discarding one warmup pass and averaging two subsequent passes to obtain $\bar t_{\text{syn}}=0.590738$ and $0.671728$ milliseconds per synthetic spectrum, respectively:
\begin{align}
C_{\text{syn}}^{\text{NPLIB1}}
&=
\frac{7{,}654{,}065 \times 0.000590738}{819}
\approx 5.521~\text{s}, \\
C_{\text{syn}}^{\text{MassSpecGym}}
&=
\frac{2{,}538{,}635 \times 0.000671728}{17{,}556}
\approx 0.097~\text{s}.
\end{align}
Each generated spectrum is counted once; epochs, repeated minibatch sampling, and stochastic input augmentation do not increase the generation count.

\paragraph{Encoder training.}
We estimate optimization time by multiplying the measured time per optimizer step by the fixed training budget:
\begin{equation}
T_{\text{train}}
=
S_1\bar{t}_1 + S_2\bar{t}_2,
\end{equation}
where $S_k$ and $\bar{t}_k$ denote the number of optimizer steps and mean step time in Phase $k$. The timings include gradient accumulation, forward and backward computation, gradient clipping, optimizer updates, and exponential moving-average updates. NPLIB1 uses 30,000 Phase~1 steps and 400 Phase~2 steps; MassSpecGym uses 80,000 and 500 steps. The resulting totals are 1.2742 and 3.4221 GPU-hours, giving
\begin{align}
C_{\text{train}}^{\text{NPLIB1}}
&=
\frac{1.2742 \times 3600}{819}
\approx 5.601~\text{s}, \\
C_{\text{train}}^{\text{MassSpecGym}}
&=
\frac{3.4221 \times 3600}{17{,}556}
\approx 0.702~\text{s}.
\end{align}
These totals include optimization on all training sources used in both phases. Combining the three components yields 14.11 seconds per test spectrum on NPLIB1 and 4.41 seconds on MassSpecGym.

\end{document}